\PassOptionsToPackage{table}{xcolor}
\PassOptionsToPackage{nameinlink,noabbrev,capitalize}{cleveref}
\documentclass[]{FudanCVL}

\usepackage{silence}
\usepackage[utf8]{inputenc}
\usepackage{amsmath,amssymb,amsfonts}
\usepackage{pifont}
\usepackage[misc]{ifsym}
\DeclareRobustCommand{\corresponding}{\text{\normalfont\Letter}}
\usepackage{xspace}
\usepackage{tabularx}
\usepackage{longtable}
\usepackage{url}
\usepackage{flafter}
\usepackage{booktabs}
\usepackage{colortbl}
\usepackage{multirow}
\usepackage{makecell}
\usepackage{environ}

\definecolor{tabInk}{HTML}{23211F}
\definecolor{tabBody}{HTML}{2E2B27}
\definecolor{tabMuted}{HTML}{6E685F}
\definecolor{tabHead}{HTML}{EAE5DC}
\definecolor{tabSubhead}{HTML}{F4F0E9}
\definecolor{tabStripe}{HTML}{F9F7F3}
\definecolor{tabRule}{HTML}{CFC7BA}
\definecolor{tabRuleLight}{HTML}{E5DFD5}
\definecolor{tabOursBg}{HTML}{ECF3EE}
\definecolor{tabRefBg}{HTML}{F3EFE8}
\definecolor{tabBestFg}{HTML}{255C43}
\definecolor{tabWarnBg}{HTML}{FAF0EE}
\definecolor{tabWarnFg}{HTML}{8B1E24}
\definecolor{tabCountBg}{HTML}{F1ECE4}

\definecolor{pilK}{HTML}{4A5864}
\definecolor{pilD}{HTML}{8B1E24}
\definecolor{pilM}{HTML}{7A6D60}
\definecolor{pilT}{HTML}{B68B55}
\definecolor{pilS}{HTML}{4F6B5E}
\definecolor{tierEFg}{HTML}{5A544C}
\definecolor{tierMFg}{HTML}{8D632A}
\definecolor{tierHFg}{HTML}{994338}
\definecolor{tierPFg}{HTML}{8B1E24}

\newcommand{\hdrow}{\rowcolor{tabHead}\noalign{\global\rownum=0}}

\newcommand{\stripes}{\rowcolors{1}{}{tabStripe}}
\AtBeginEnvironment{table}{\stripes}
\AtBeginEnvironment{table*}{\stripes}
\newcommand{\thdr}[1]{{\sffamily\bfseries\color{tabInk}#1}}
\newcommand{\tsub}[1]{{\sffamily\color{tabMuted}#1}}
\newcommand{\thstrut}{\rule[-0.50ex]{0pt}{2.25ex}}
\newcommand{\mps}[1]{{\fontsize{6.1pt}{7.2pt}\selectfont\color{tabMuted}(#1)}}
\newcommand{\tbest}[1]{{\bfseries\color{tabInk}#1}}
\newcommand{\twarn}[1]{{\color{tabWarnFg}#1}}
\newcommand{\tiertick}[1]{{\color{#1}\rule[-0.25ex]{2.2pt}{1.50ex}}\hspace{4.5pt}}
\newcommand{\pilchip}[2]{%
  {\setlength{\fboxsep}{1.1pt}%
  \colorbox{#1}{\makebox[1.35em][c]{\rule[-0.16ex]{0pt}{1.42ex}\sffamily\bfseries\color{white}#2}}}%
}
\newcommand{\cntpill}[1]{%
  {\setlength{\fboxsep}{1.3pt}%
  \colorbox{tabCountBg}{\makebox[1.7em][c]{\rule[-0.12ex]{0pt}{1.35ex}\sffamily\bfseries\color{tabInk}#1}}}%
}

\renewcommand{\toprule}{\Xhline{0.85pt}}
\newcommand{\hdrule}{\Xhline{0.55pt}}

\newcommand{\tabmid}{\noalign{\global\arrayrulewidth=0.45pt}\arrayrulecolor{tabRule}\hline\arrayrulecolor{black}}
\newcommand{\tabhair}{\noalign{\global\arrayrulewidth=0.30pt}\arrayrulecolor{tabRuleLight}\hline\arrayrulecolor{black}}
\renewcommand{\bottomrule}{\Xhline{0.85pt}}
\RenewExpandableDocumentCommand{\cmidrule}{d() m}{\Xcline{#2}{0.4pt}}
\newcommand{\grules}[1]{\noalign{\global\arrayrulewidth=0.45pt}\arrayrulecolor{tabRule}#1\arrayrulecolor{black}}

\makeatletter
\newdimen\ft@ta \newdimen\ft@tb \newdimen\ft@wa \newdimen\ft@wb \newdimen\ft@t
\NewEnviron{fittab}[2]{%
  \def\ft@measure##1{\setbox0=\hbox{\setlength{\tabcolsep}{##1}\begin{tabular}{#2}\BODY\end{tabular}}}%
  \ft@ta=0pt \ft@measure{\ft@ta}\ft@wa=\wd0
  \ft@tb=4pt \ft@measure{\ft@tb}\ft@wb=\wd0
  \@tempcnta=0
  \loop
    \ifdim\ft@wb=\ft@wa \ft@t=\ft@tb \else
      \ft@t=\dimexpr\ft@tb+(#1-\ft@wb)*\numexpr\dimexpr\ft@tb-\ft@ta\relax\relax/\numexpr\dimexpr\ft@wb-\ft@wa\relax\relax\relax
    \fi
    \ifdim\ft@t<.5pt \ft@t=.5pt \fi
    \ft@ta=\ft@tb \ft@wa=\ft@wb \ft@tb=\ft@t \ft@measure{\ft@tb}\ft@wb=\wd0
    \advance\@tempcnta 1
  \ifnum\@tempcnta<6 \repeat
  \setlength{\tabcolsep}{\ft@tb}%
  \begin{tabular}{#2}\BODY\end{tabular}}
\makeatother

\newcommand{\methodname}{RoboMurphy\xspace}

\newcommand{\numModelsWord}{five\xspace}

\newcommand{\numModelsFullWord}{four\xspace}

\newcommand{\numTasks}{101\xspace}
\newcommand{\numScenes}{202\xspace}

\newcommand{\numTiersWord}{four\xspace}
\newcommand{\numEasyTasks}{26\xspace}
\newcommand{\numMidTasks}{25\xspace}

\newcommand{\numPillarsWord}{five\xspace}

\newcommand{\numThemesWord}{five\xspace}

\newcommand{\numPrimitivesWord}{seven\xspace}
\newcommand{\numMechanisms}{16\xspace}

\newcommand{\numToolsWord}{six\xspace}
\newcommand{\numLatent}{32\xspace}
\newcommand{\numParametric}{69\xspace}

\newcommand{\numHardenedFinal}{17\xspace}

\definecolor{symYes}{HTML}{2B6A4D}
\definecolor{symNo}{HTML}{B85450}
\definecolor{symPart}{HTML}{B57B2C}
\newcommand{\yes}{{\color{symYes}\ding{51}}}
\newcommand{\no}{{\color{symNo}\ding{55}}}
\newcommand{\partly}{{\color{symPart}$\sim$}}

\hypersetup{
  pdftitle={RoboMurphy: Benchmarking Closed-Loop Recovery of Robot-Use Agents under Chained Physical Traps},
  pdfauthor={Zhiquan Wu, Kaining Ying, Guanglu Wan, Jie Hu, Henghui Ding}
}

\crefname{section}{Section}{Sections}
\crefname{table}{Table}{Tables}
\crefname{figure}{Figure}{Figures}
\crefname{equation}{Equation}{Equations}
\renewcommand{\topfraction}{0.88}
\renewcommand{\bottomfraction}{0.60}
\renewcommand{\textfraction}{0.10}
\renewcommand{\floatpagefraction}{0.78}
\makeatletter
\def\fps@figure{tb}
\def\fps@table{tb}
\makeatother
\newcommand{\icon}[1]{\raisebox{-0.2em}{\includegraphics[height=1.0em]{figures/icons/#1}}}
\newcommand{\mdl}[2]{\icon{#2}\hspace{2.5pt}#1}

\title{\vspace{-1pt}{\fontsize{18.5pt}{22pt}\selectfont \methodname: Benchmarking Closed-Loop Recovery of Robot-Use Agents under Chained Physical Traps}}

\author[1]{Zhiquan Wu}
\author[1]{Kaining Ying}
\author[2]{Guanglu Wan}
\author[2]{Jie Hu}
\author[1,\corresponding]{Henghui Ding}

\affiliation[1]{Fudan University}
\affiliation[2]{Meituan}
\contribution[\corresponding]{Corresponding author}

\abstract{Robot-use agents (RUAs), general-purpose vision-language models that operate robots through low-level tool calls, are increasingly evaluated on nominal manipulation, yet real environments are full of hidden obstacles: payloads too heavy to lift, drawers locked by rotary handles, lids pinned shut, and appliances lacking power.
We introduce \textbf{\methodname}, a benchmark measuring whether RUAs can detect such failures, infer their physical cause, and recover through pure continuous control.
\methodname comprises \numTasks bimanual tabletop tasks and \numScenes scenes in Isaac Sim 5.1, pairing one to four chained physical traps with a trap-free counterfactual across \numTiersWord tiers, \numPillarsWord pillars, and \numThemesWord indoor themes.
We evaluate \numModelsWord models over 886 Trap and Normal episodes, with \numModelsFullWord covering all \numTasks tasks.
Across the \numModelsFullWord full-suite models, mean Trap success drops from 64.4\% on single-trap Easy tasks to 27.0\% on four-trap Pro tasks, averaging 45.5\% overall and revealing substantial challenges in closed-loop physical reasoning and dynamics-aware recovery.
}

\metadata[Website]{\url{https://FudanCVL.github.io/robotics/robomurphy/}}
\metadata[Code]{\url{https://github.com/FudanCVL/RoboMurphy}}
\metadata[Email]{\email{hujie39@meituan.com}, \email{henghui.ding@gmail.com}}

\begin{document}

\maketitle

\vspace{-4pt}
\begin{figure}[!h]
\centering
\includegraphics[width=\textwidth]{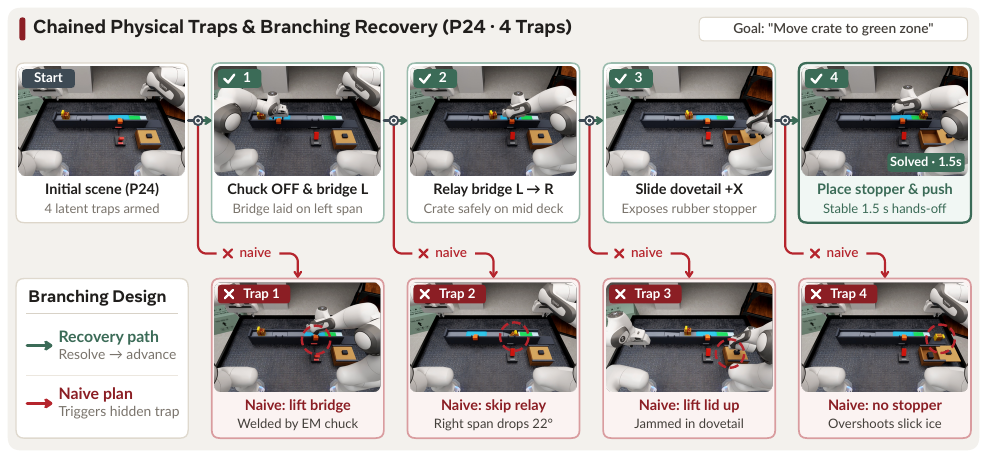}
\caption{\textbf{Chained Physical Traps and Branching Recovery in \methodname.} Four-stage trap-recovery tree on \texttt{P24}: naive actions trigger latent physical traps (bottom, red), whereas feedback-driven recovery resolves each constraint along the upper spine (green).}
\label{fig:teaser}
\end{figure}

\section{Introduction}
\label{sec:intro}

Recent advances in vision-language models have enabled general-purpose agents to reason and act through tool calls in digital environments~\cite{yao2023react,xie2024osworld}.
This paradigm is now extending to the physical world as \emph{robot-use agents} (RUAs) that perceive camera observations and control robots directly through low-level motor interfaces~\cite{robowild2026,ying2026roboescape,renhang2026roboquest}.
Yet real physical environments rarely cooperate with an agent's first plan.
Murphy's law states that anything that can go wrong will go wrong: a toolbox may exceed lifting torque, a drawer may stay locked until a front rotary handle is turned $90^{\circ}$, a hinged lid may remain pinned shut, or an appliance may stay dark because a rear breaker is off.
Making RUAs reliable therefore requires evaluating not only nominal execution, but whether an agent can notice when a plan fails, infer the hidden physical cause from feedback, and adapt.

Existing benchmarks isolate only parts of this problem.
Standard manipulation suites~\cite{james2020rlbench,liu2023libero,nasiriany2024robocasa,chen2025robotwin2} primarily evaluate nominal execution and generalization without adversarial hidden traps designed to defeat the obvious plan; physical-reasoning suites study single-action physical puzzles with feedback across attempts~\cite{bakhtin2019phyre} or open-loop visual prediction~\cite{tung2023physionpp,chow2025physbench} rather than continuous closed-loop control; and failure-analysis methods~\cite{liu2023reflect,duan2024aha} operate offline or over discrete skills.
Recent RUA benchmarks add motor-level control over long horizons~\cite{ying2026roboescape,renhang2026roboquest}, but focus primarily on exploration and symbolic dependencies.
Concurrent physical-reasoning suites study creative task mutations~\cite{lin2026robowits}, coding-agent spatial puzzles~\cite{wang2026roboarc}, planar pushing under physical ambiguity~\cite{chen2026samelook}, or single-arm failure recovery with shell scripting~\cite{xie2026leaf}, leaving single-attempt, motor-only bimanual recovery across chained physical traps largely untested.

To address this gap, we introduce \textbf{\methodname}, a benchmark in Isaac Sim 5.1 where every task is designed so that the obvious plan fails for a physical reason.
\methodname comprises \numTasks bimanual tabletop tasks spanning \numScenes scenes, each embedding one to four \emph{chained physical traps} paired with a trap-free counterfactual under the same instruction (\Cref{fig:teaser}).
Tasks span \numTiersWord difficulty tiers from Easy to Pro, \numPillarsWord physical-reasoning pillars---kinematics, implicit dynamics, articulated mechanisms, tool extension, and system state---and \numThemesWord photorealistic indoor themes.
Agents operate a Dual Franka Panda strictly through \numToolsWord continuous motor tools using only three-view path-traced images and 14-DoF proprioception, with no object poses, grasp primitives, shell access, or trap hints.
To test feedback-driven recovery in a single attempt without resets, tasks enforce \emph{mechanism-level reversibility} so triggering a trap incurs a step cost rather than an irrecoverable dead end.

A key challenge in evaluating physical recovery is that agents may succeed by bypassing the intended obstacles.
For example, an agent can hold a seesaw level with a gripper instead of using a counterweight.
Through physical probes and closed-loop rollout audits, we eliminated such shortcuts in 43 tasks while verifying the solvability of all \numTasks tasks in both modes with scripted reference controllers.

We evaluate \numModelsWord models over 886 Trap and Normal episodes under a unified single-seed protocol, with \numModelsFullWord covering the full \numTasks-task suite.
Trap success spans 2.0\% to 72.3\% overall, with the best observed rates dropping from 92.3\% on single-trap Easy tasks to 52.0\% on four-trap Pro tasks and collapsing to 45.5\% on implicit dynamics versus 90.9\% in paired normal scenes for the strongest model.
Milestone and counterfactual diagnostics further show that failures stall in long \emph{progress-then-plateau} stretches rather than dead ends, while trap-free scenes reveal substantial nominal over-caution.
These findings highlight the persistent gap between noticing a physical anomaly and executing calibrated, dynamics-aware bimanual recovery.

\begin{table}[t]
\centering
\caption{\textbf{Comparison with Related Robot and Physical Reasoning Benchmarks.} \emph{RUA}: general-purpose model controls the robot directly through low-level motor tools without predefined grasp primitives. \emph{Bimanual}: dual-arm coordination. \emph{Chained Traps}: sequential physical obstacles that invalidate a direct grasp-and-place plan. \emph{Latent Physics}: hidden mass, friction, or balance parameters revealed only through interaction. \emph{Paired}: matched trap and trap-free scenes. \emph{Progress Tracking}: quantitative partial-progress or milestone scoring beyond binary task success. \partly: partial support.}
\label{tab:compare}
\footnotesize
\renewcommand{\arraystretch}{1.14}
\begin{fittab}{\textwidth}{lcccccc}
\toprule
\hdrow \thstrut\thdr{Benchmark} & \thdr{RUA} & \thdr{Bimanual} & \thdr{Chained Traps} & \thdr{Latent Physics} & \thdr{Paired} & \thdr{Progress Tracking} \\
\hdrule
LIBERO~\cite{liu2023libero} & \no & \no & \no & \no & \no & \no \\
RoboTwin 2.0~\cite{chen2025robotwin2} & \no & \yes & \no & \no & \no & \no \\
RoboDojo~\cite{chen2026robodojo} & \no & \yes & \no & \no & \no & \yes \\
\tabmid
EmbodiedLab~\cite{gao2026embodiedlab} & \yes & \no & \partly & \yes & \no & \yes \\
RoboWits~\cite{lin2026robowits} & \partly & \yes & \partly & \partly & \partly & \yes \\
RoboARC~\cite{wang2026roboarc} & \partly & \yes & \partly & \no & \no & \yes \\
VIP-Bench~\cite{chen2026samelook} & \partly & \no & \no & \yes & \no & \yes \\
LEAF~\cite{xie2026leaf} & \yes & \no & \partly & \yes & \no & \partly \\
\tabmid
\rowcolor{tabOursBg}\textbf{\color{tabInk}\methodname~(Ours)} & \yes & \yes & \yes & \yes & \yes & \yes \\
\bottomrule
\end{fittab}
\end{table}

\section{Related Work}
\label{sec:related}

\Cref{tab:compare} contrasts \methodname with representative manipulation, physical-reasoning, and robot-use agent benchmarks.

\noindent\textbf{Manipulation Benchmarks.}
RLBench~\cite{james2020rlbench}, Meta-World~\cite{yu2020metaworld}, robosuite~\cite{zhu2020robosuite}, CALVIN~\cite{mees2022calvin}, LIBERO~\cite{liu2023libero}, and VLABench~\cite{zhang2025vlabench} provide standardized tabletop tasks for learned policies, with bimanual coordination studied in Bi-DexHands~\cite{chen2022bidexhands} and RoboTwin 2.0~\cite{chen2025robotwin2}.
Large-scale and photorealistic platforms include Habitat 2.0~\cite{szot2021habitat}, BEHAVIOR-1K~\cite{li2022behavior1k}, Orbit~\cite{mittal2023orbit}, RoboCasa~\cite{nasiriany2024robocasa}, ManiSkill3~\cite{tao2024maniskill3}, RoboDojo~\cite{chen2026robodojo}, and Genie Sim 3.0~\cite{agibot2026geniesim3}.
These suites primarily evaluate nominal execution and generalization across diverse skills rather than embedding hidden physical traps engineered to defeat the obvious strategy.
\methodname reuses 3D assets from RoboDojo, RoboWild, and Genie Sim but inverts the design goal, placing physical obstacles that make the intended trajectory fail.

\noindent\textbf{Robot-Use Agents.}
Language models have been grounded in robot skills~\cite{ahn2022saycan,huang2022inner}, code~\cite{liang2023code}, and 3D value maps~\cite{huang2023voxposer}, and vision-language-action models map observations directly to actions~\cite{brohan2023rt2,kim2024openvla,black2024pi0,geminirobotics2025}.
Instruction-following suites such as ALFRED~\cite{shridhar2020alfred} evaluate high-level household plans. A newer line evaluates general-purpose models that control robots through tool calls: EmbodiedBench~\cite{yang2025embodiedbench} and Embodied Agent Interface~\cite{li2024embodied} use high-level actions, while RoboWild~\cite{robowild2026}, RoboQuest~\cite{renhang2026roboquest}, COIN~\cite{wang2026coin}, Embodied Playground~\cite{chen2026embodied}, and RoboEscape~\cite{ying2026roboescape} expose motor-level interfaces.
Complementarily, HATCH~\cite{charania2026hatch} defines physically replicable, sensor-scored hardware task chains for verifiable manipulation, EmbodiedLab~\cite{gao2026embodiedlab} asks agents to infer hidden properties through experiments, and MirrorCraft~\cite{gao2026mirrorcraft} pairs episodes under hidden rule changes.
Closest to our setting, RoboEscape evaluates RUAs in Isaac Sim through low-level tools; its difficulty derives from multi-room exploration, clue gathering, and irreversible doors for a single-arm mobile robot, whereas \methodname targets contact-rich, bimanual physical obstacles that invalidate the direct manipulation plan.

\noindent\textbf{Physical Reasoning and Failure Recovery.}
PHYRE~\cite{bakhtin2019phyre} poses single-action physical puzzles with feedback across attempts, while Physion~\cite{bear2021physion}, Physion++~\cite{tung2023physionpp}, and PhysBench~\cite{chow2025physbench} measure whether models predict physical outcomes or infer latent properties such as mass and friction from images and video, alongside interactive video world-model benchmarks~\cite{ying2026wbench,ying2026wbenchlong}.
Inner Monologue~\cite{huang2022inner}, Reflexion~\cite{shinn2023reflexion}, REFLECT~\cite{liu2023reflect}, and AHA~\cite{duan2024aha} use language feedback to detect, explain, or correct failures, typically over discrete skills or offline logs.
Four concurrent suites bring physical reasoning into closed-loop manipulation from complementary angles:
RoboWits~\cite{lin2026robowits} uses a multi-agent pipeline in Genesis to generate 200 bimanual creative problem-solving tasks spanning rigid, soft, and assembly challenges via seed mutations, evaluated primarily on fine-tuned VLAs and zero-shot policies;
RoboARC~\cite{wang2026roboarc} poses 90 MuJoCo spatial-constraint puzzles covering narrow passages, interlocking, and deformables, contrasting privileged-state and standard regimes for coding agents with calibrated RGB-D and assisted grasping;
VIP-Bench and AP-SysID~\cite{chen2026samelook} pair visible and hidden counterweights in single-arm planar T-block pushing to isolate online friction and center-of-mass identification for downstream planners; and
LEAF~\cite{xie2026leaf} studies single-arm failure recovery across 40 MuJoCo/LIBERO tasks comprising 34 single-cause and 6 chained failures, evaluating both in-attempt repair and cross-attempt recovery with shell scripting, and highlights causal diagnosis as the primary bottleneck for frontier agents.
\methodname complements these benchmarks by unifying 1--4 interdependent bimanual traps across five physical pillars under reversible, single-attempt, motor-only 14-DoF control in path-traced Isaac Sim, paired with trap-free counterfactuals, 100\% scripted continuous-control oracles, milestone-level plateau diagnostics, and closed-loop physical shortcut auditing.

\begin{figure}[t]
\centering
\includegraphics[width=\textwidth]{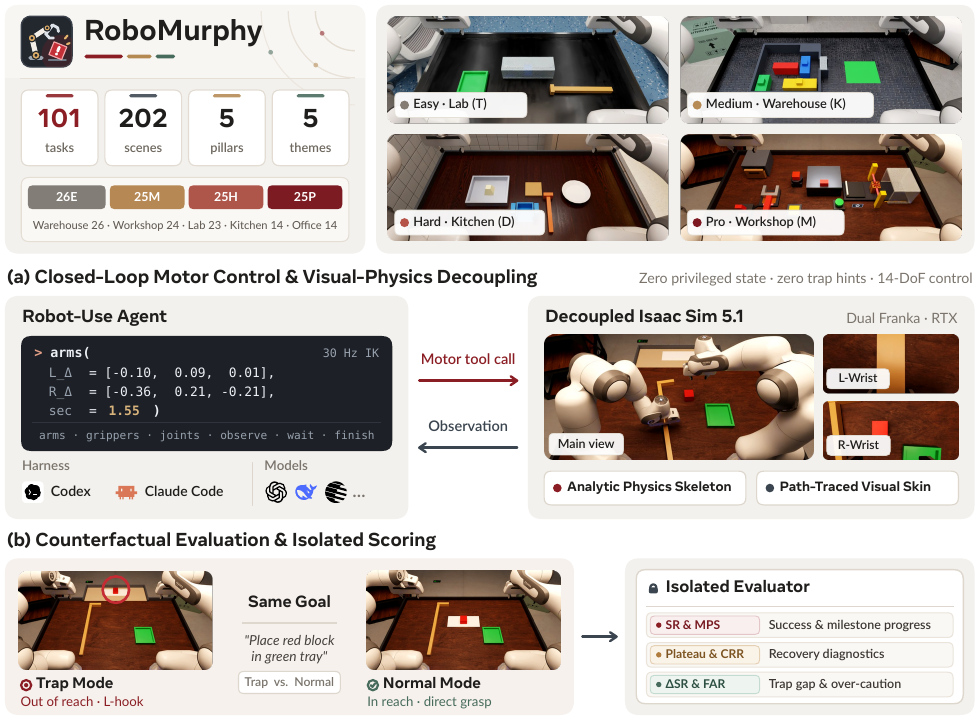}
\caption{\textbf{Overview of the \methodname Benchmark.} \textbf{Top:} suite composition across \numTasks tasks and \numScenes scenes with four representative environments. \textbf{(a)} Closed-loop control through \numToolsWord continuous motor tools over three-view path-traced observations and 14-DoF proprioception, with analytic collision physics decoupled from the 3D visual skin. \textbf{(b)} Paired Trap/Normal counterfactual evaluation with isolated scoring over a 2.0\,s post-\texttt{finish} settle window.}
\label{fig:pipeline}
\end{figure}

\section{\methodname}
\label{sec:benchmark}

A \methodname episode places a fixed-base Dual Franka Panda in front of an everyday tabletop scene inside Isaac Sim 5.1.
The agent receives a pure goal instruction, such as stowing a thermos inside a cubby, retrieving a hard drive from a cabinet, or heating a burger in a microwave, whose direct execution is blocked by one to four chained physical traps.
\Cref{fig:pipeline} summarizes the benchmark architecture, and \Cref{fig:gallery} in \Cref{app:stats} shows ten representative scenes spanning all \numPillarsWord capability pillars, \numTiersWord difficulty tiers, and \numThemesWord indoor themes.

\noindent\textbf{Design Desiderata.}
We build \methodname around five requirements.
\textbf{(D1) Trap necessity:} the obvious plan implied by the instruction must fail for a physical reason that is resolvable by a different strategy.
\textbf{(D2) Verified solvability:} every task must be solved in both trap and normal modes by a scripted 14-DoF reference controller using the same robot and physics, so failures reflect the agent rather than the scene.
\textbf{(D3) No privileged information:} the agent sees only images and proprioception, and neither the prompt nor the scene reveals hidden trap mechanics or solution procedures.
\textbf{(D4) Shortcut resistance:} the success predicate must not be satisfiable by unintended means, enforced through physical anti-cheat probes, hands-off checks, dwell timers, and closed-loop rollout audits (\Cref{subsec:gaming}).
\textbf{(D5) Mechanism-level reversibility:} because latent traps cannot be identified from a static first frame, triggering a trap mechanism incurs only a step/budget cost rather than an irrecoverable mechanical lock-in, decoupling blind initial probing from feedback-driven recovery without requiring episode resets. The sole physical irreversibility exception arises from the open front workbench edge reserved for the robot bases, where pushing or squeezing an object off the table causes unrecoverable loss, as in \texttt{P04}.

\subsection{Task Taxonomy and Counterfactual Pairing}
\label{subsec:taxonomy}

\noindent\textbf{Five Capability Pillars.}
The \numTasks tasks are stratified across \numPillarsWord capability pillars:
\begin{itemize}
\item \textbf{K --- Kinematics and Spatial Geometry} (22 tasks; e.g., \texttt{E01, E15, M01, M15, H01, H18, P11, P25}): low overhangs, narrow cubbies, jammed sliding trays, full-depth partitions with small pass-through windows, blocked shelves, enclosed turntables, linked sliders, and sliding-block Klotski docking clearances.
\item \textbf{D --- Implicit Dynamics, Friction, and Instability} (22 tasks; e.g., \texttt{E03, E13, E25, M03, M14, H04, H13, P24}): unliftable 6.5--8.5\,kg payloads exceeding arm torque limits, eccentric hidden-lead boxes, collapsible bridges, balanced seesaws and cantilever racks requiring counterweights, spring-return doors requiring weighted props, wedged cylinders, and ultra-low-friction inverted-frustum blocks that slip out of direct parallel-jaw grasps.
\item \textbf{M --- Articulated Mechanisms and Interlocks} (18 tasks; e.g., \texttt{E04, E11, E16, M05, M16, H05, H12, P05, P21}): $90^{\circ}$ rotary-lock drawers, disguised sliding doors, push-to-open latches in handle-less drawers, pin-locked hinged lids, dovetail sliding lids, anti-tip interlocked dual drawers, multi-turn screw jars, high-torque rotary valves, multi-stage lockboxes, and rigidly coupled opposing shutters.
\item \textbf{T --- Tool Extension and Non-Contact Fields} (19 tasks; e.g., \texttt{E07, E18, E24, M08, M17, H08, H15, P08, P23}): targets beyond direct reach or inside narrow ducts requiring L-hooks, push rods, rakes steering around internal pillars, through-glass magnetic extraction and mazes, coaxial magnetic rod coupling to double tool length, and layered friction-plus-rim stabilization on tilted ramps.
\item \textbf{S --- System State and Causal Troubleshooting} (20 tasks; e.g., \texttt{E09, E12, E14, M10, M13, H10, H14, P15, P20}): unpowered appliances whose breakers or fuses sit behind dividers or in hidden drawers, energized electromagnetic chucks, optical light-curtain interlocks, tare-and-weigh and band-weight spring scales with decoy weights, simultaneous dual-button lifts, metal-versus-ceramic microwave safety rules, and chained multi-appliance workflows.
\end{itemize}

\begin{table}[t]
\centering
\caption{\textbf{Difficulty Tiers and Structural Composition.} Trap-chain depth scales from one trap in Easy to four in Pro across \numTasks tasks and \numScenes paired scenes. Call budgets and scripted oracle durations report min--max with the tier mean in parentheses.}
\label{tab:tiers}
\scriptsize
\renewcommand{\arraystretch}{1.15}
\begin{fittab}{\textwidth}{lcccc c ccc}
\toprule
\hdrow \thstrut\thdr{Tier} & \thdr{Tasks} & \thdr{Traps} & \thdr{Lat.\ / Par.} & \thdr{Scenes} & & \thdr{Call Budget} & \thdr{Trap Oracle (s)} & \thdr{Normal Oracle (s)} \\
\hdrule
\tiertick{tierEFg}\textbf{\color{tabInk}Easy} {\color{tabMuted}(\texttt{E01--E26})} & 26 & 1 & 9 / 17 & 52 & & 100--120 \mps{112.1} & 9.4--38.7 \mps{16.4} & 3.7--26.2 \mps{10.3} \\
\tiertick{tierMFg}\textbf{\color{tabInk}Medium} {\color{tabMuted}(\texttt{M01--M25})} & 25 & 2 & 8 / 17 & 50 & & 145--160 \mps{151.0} & 15.0--72.4 \mps{26.0} & 5.6--44.9 \mps{12.3} \\
\tiertick{tierHFg}\textbf{\color{tabInk}Hard} {\color{tabMuted}(\texttt{H01--H25})} & 25 & 3 & 8 / 17 & 50 & & 190--215 \mps{207.2} & 18.4--77.7 \mps{35.7} & 4.4--67.4 \mps{15.7} \\
\tiertick{tierPFg}\textbf{\color{tabInk}Pro} {\color{tabMuted}(\texttt{P01--P25})} & 25 & 4 & 7 / 18 & 50 & & 240--270 \mps{262.8} & 28.6--91.1 \mps{50.6} & 4.4--82.4 \mps{24.4} \\
\tabmid
\rowcolor{tabRefBg}\textbf{\color{tabInk}Total / All} & \tbest{\numTasks} & \tbest{1--4} & \tbest{\numLatent{} / \numParametric} & \tbest{\numScenes} & & \tbest{100--270} \mps{182.6} & \tbest{9.4--91.1} \mps{32.0} & \tbest{3.7--82.4} \mps{15.6} \\
\bottomrule
\end{fittab}
\end{table}

\noindent\textbf{Four Difficulty Tiers and Five Themes.}
\Cref{tab:tiers} summarizes the \numTiersWord difficulty tiers, comprising \numEasyTasks Easy tasks and \numMidTasks each in Medium, Hard, and Pro.
Trap-chain depth scales monotonically from one trap in Easy to four coupled traps in Pro, with cross-pillar chaining in Hard and Pro, such as pairing a $90^{\circ}$ rotary-lock drawer, a counterweight seesaw, and a tilted ramp in \texttt{P03}, or an electromagnetic chuck, twin collapsible bridge spans, a dovetail box, and a tilted ice dock in \texttt{P24}.
Tasks span \numThemesWord photorealistic indoor themes---14 \emph{kitchen}, 14 \emph{office}, 24 \emph{workshop}, 23 \emph{lab}, and 26 \emph{warehouse} tasks---distributing physical difficulty across distinct visual backdrops.
We exclude obstacles that pilot runs showed to be trivially resolved, such as a plain left-to-right handoff between arms, so that even Easy traps require a change of strategy.
\Cref{app:catalog} catalogs all \numTasks tasks with their trap chains.

\noindent\textbf{Counterfactual Trap/Normal Pairing.}
Every task implements both a \texttt{trap} mode and a \texttt{normal} counterfactual mode sharing the exact same instruction, yielding \numScenes scenes in total.
Across the \numTasks tasks, \numLatent are \textbf{latent-parameter pairs}---including 21/22 in \textbf{D}, 7/18 in \textbf{M}, 3/20 in \textbf{S}, and 1/19 in \textbf{T} (\Cref{fig:budget_stats}(c))---whose primary obstacles stem from latent physical properties such as hidden mass, center of mass, friction, electromagnetic hold, spring stiffness, or joint damping that cannot be inferred from a static first frame alone, requiring agents to probe and react to physical feedback.
The remaining \numParametric pairs are \textbf{parametric-geometry pairs} in which the normal mode widens clearances, opens latches, removes blockers, or supplies power so the direct plan succeeds.
Evaluating every model on both modes (\Cref{subsec:counterfactual}) serves two purposes: comparing paired trap and normal outcomes attributes failures to the obstacles rather than generic control difficulty (D1), and normal-mode behavior quantifies over-caution when nothing is wrong.

\subsection{Platform, Primitives, and Visual-Physics Decoupling}
\label{subsec:physics}

\noindent\textbf{Dual Franka Panda Platform and Physical Primitives.}
Each scene places two fixed-base Franka Panda arms with 14 arm DoFs and two parallel-jaw grippers on a tabletop workbench bounded by guardrails along the left, right, and rear edges, while keeping the front edge open for the robot bases.
PhysX simulates rigid-body contact at 240\,Hz and control executes at 30\,Hz via inverse kinematics.
Arm joint effort limits are calibrated so standard payloads up to $\approx 2.5$\,kg lift cleanly, whereas heavy 6.5--8.5\,kg crates stall vertically yet slide horizontally on low-friction runners.
Rather than scripting bespoke animations, all \numTasks tasks compose analytic USD rigid bodies with \numMechanisms reusable mechanism classes grouped into \numPrimitivesWord primitive families (\Cref{app:stats}), coupled through physical constraints and stateful 240\,Hz callbacks, such as locking a hinge until a wedge is removed and a detent pin is pressed or enforcing real-time fuse-brake interlocks.

\noindent\textbf{Visual-Physics Decoupling.}
Replacing simple colliders directly with high-polygon 3D meshes often destabilizes tight clearances, disrupts grasps, or introduces non-convex interpenetration.
\methodname therefore separates collision dynamics from rendering: every dynamic body, collider, mass, friction binding, and PhysX joint remains intact as an invisible analytic skeleton, while standalone hero rigid bodies are skinned with 60 physics-stripped 3D mesh template configurations sourced from RoboDojo~\cite{chen2026robodojo} and Genie Sim~\cite{agibot2026geniesim3}.
Functional mechanisms retain analytic geometry with textured surface materials that preserve underlying friction bindings. Each of the \numThemesWord indoor themes uses a visual-only room from Genie Sim or RoboWild~\cite{robowild2026}, with selected themes additionally including perimeter props from RoboWild and Isaac Sim, all rendered under RTX PathTracing; full simulator, controller, and rendering parameters appear in \Cref{app:stats}.

\subsection{Verification and Shortcut Auditing}
\label{subsec:verification}

To ensure that failures reflect genuine physical-reasoning limits rather than broken scenes or reward loopholes, every task is verified end-to-end under full path tracing and 3D skinning.
First, scripted 14-DoF continuous-control reference controllers solve all \numTasks Trap tasks in 32.0\,s on average and all \numTasks Normal tasks in 15.6\,s at $\text{MPS}=1.00$ (\Cref{tab:tiers}), certifying solvability (D2).
Second, because reference controllers follow the intended plan and never search for exploits (D4), every task undergoes automated static de-spoiler and clearance checks across all \numTasks tasks, targeted live physical anti-cheat probes on 26 high-risk tasks---covering direct-reach displacement, unbridged-gap blocking, and non-latched interlock checks---and closed-loop rollout auditing across iterative hardening rounds (\Cref{subsec:gaming}), with both reference controllers re-verified after every patch.
Third, structured step-by-step call and state logs support verification, enabling post-hoc trajectory auditing across all \numModelsWord evaluated models to verify that identified shortcut classes were systematically closed across iterative hardening rounds; unit tests, settling checks, and replay-fidelity guards are detailed in \Cref{app:stats,app:hardening}.

\section{Evaluation Protocol}
\label{sec:protocol}

\noindent\textbf{Motor Interface and Observations.}
Agents control Isaac Sim 5.1 through \numToolsWord continuous motor tools, with full schemas, camera parameters, and the verbatim prompt in \Cref{app:prompt}:
\texttt{observe} returns a three-view path-traced composite---a panoramic front view plus left and right wrist views---alongside 14-DoF proprioception covering joint positions and velocities, fingertip poses, and gripper openings;
\texttt{arms} moves either or both end-effectors via relative translation and rotation under interpolated 30\,Hz inverse kinematics;
\texttt{joints} applies incremental joint-space deltas;
\texttt{grippers} sets parallel-jaw finger openings;
\texttt{wait} advances physics while holding current targets to observe rolling, tipping, or rebound; and
\texttt{finish} holds the robot steady for a 2.0\,s physical settle verification window before scoring and ending the episode.
Every motion tool returns a fresh observation.
There are no teleports, grasp primitives, object poses, segmentation masks, shell access, or code execution; all perception, geometry, and planning happen inside the model.

\noindent\textbf{Task Prompt.}
The prompt gives the goal instruction, world frame, mount locations, shared workspace bounds, camera layout, and call budget.
The system prompt does not enumerate trap types or mitigation strategies; it only asks the agent to inspect feedback after each action and adapt rather than repeat a failed motion.
Instructions focus on task goals rather than solution procedures, such as ``open the transparent storage jar and move the red tea box onto the blue mat,'' while scene text that would reveal a trap, such as a ``BLOCKED'' sign, is replaced by neutral indicator lamps; all \numTasks task summaries appear in \Cref{app:catalog}.

\noindent\textbf{Call Budgets.}
Each task has a fixed budget $B$ of robot tool calls: 100--120 for Easy, 145--160 for Medium, 190--215 for Hard, and 240--270 for Pro, averaging 182.6 calls (\Cref{tab:tiers}).
Budgets were set to 1.5$\times$ initial pilot allowances after pilot episodes showed that tighter budgets truncated otherwise progressing attempts.
If the agent reaches $B-1$ calls, the harness issues \texttt{finish} as call $B$.

\noindent\textbf{Success and Progress.}
\textbf{Success} ($\text{SR}\in\{0,1\}$) requires satisfying all task-completion predicates, including hands-off conditions where both grippers clear the relevant structure and continuous stability dwell timers where required, with episode scoring finalized after a 2.0\,s post-\texttt{finish} settle window.
Each task also defines $K=2$--6 ordered scored milestone predicates $m_1,\dots,m_K$---with up to 7 logged milestone flags including auxiliary diagnostics---weighted by $w_k\in(0,1]$ to mark individual trap resolutions, such as \texttt{wedge\_removed}, \texttt{cam\_unlocked}, \texttt{hasp\_unlocked}, \texttt{lid\_opened}, and \texttt{placed} in \texttt{H05}.
The \textbf{milestone progress score} is
\begin{equation}
\text{MPS} = \begin{cases} 1 & \text{if } \text{SR}=1, \\ \max\bigl(\{0\} \cup \{w_k : m_k \text{ achieved}\}\bigr) & \text{otherwise.} \end{cases}
\end{equation}

\noindent\textbf{Recovery Diagnostics.}
The harness logs every call with the simulator's evaluation state, from which we compute:
the \textbf{conditional recovery rate} (CRR), $\Pr(\text{SR}=1)$ over episodes in which an execution error or trap event was logged and the agent subsequently changed its action;
the \textbf{anomaly detection latency} (ADL), the number of calls between the first logged anomaly and the next non-\texttt{observe}/non-\texttt{wait} action with a different signature, including \texttt{finish}; and
the \textbf{stubborn looping rate} (SLR), the share of episodes with three consecutive identical motion actions, excluding \texttt{observe}, \texttt{wait}, and \texttt{finish}, after rounding arguments to 0.01.
Because ADL and SLR only detect literal repetition, we complement them with two milestone-timeline measures:
the \textbf{first-progress share}, the fraction of an episode's calls elapsed before its first milestone, and the \textbf{plateau share}, the fraction of calls after the last newly achieved milestone, or all calls if none is achieved.
A high plateau share in a failed episode indicates that the agent kept acting without converting effort into progress.

\noindent\textbf{Paired Counterfactual Metrics.}
Every completed (seed, task) pair with valid runs in both modes is evaluated along two complementary axes.
\emph{Paired Trap SR} and \emph{paired Normal SR} measure success over the matched pair set, with gap $\Delta\text{SR} = \text{Normal SR} - \text{Trap SR}$.
The four joint outcomes partition all pairs into the \textbf{paired consistency score} (PCS) for tasks solved in both modes, \textbf{trap-only failure} when failing Trap but passing Normal, \textbf{base control failure} when failing both modes, and \textbf{reverse gap} when passing Trap but failing Normal.
To quantify unnecessary probing when no obstacle exists, the \textbf{false-alarm / over-caution rate} (FAR) flags a Normal episode if either (i) it exhibits a reverse gap, or (ii) it exceeds $2.5\times$ the Normal oracle simulated duration with more than 25 calls or exceeds 30 calls when the Normal oracle finishes within 12\,s.
We also report the mean Normal-to-oracle simulated time ratio (\emph{Time}$\times$) over solved Normal runs.

\noindent\textbf{Models, Seeds, and Coverage.}
The tool server is model-agnostic: every evaluated harness runs under identical sandbox isolation with shell, web search, persistent memory, and external plugins disabled, receiving identical prompts and path-traced scenes under the task call budgets with one scored attempt per seed and zero \texttt{api\_error} episodes retained.
We evaluate \numModelsWord models at reasoning effort \texttt{medium} on the final audited \numTasks-task suite under a unified single-seed protocol on \texttt{seed 0} with the 2.0\,s post-\texttt{finish} physical settle window, retroactively verified via full-realism offline replay audits over all failed \texttt{model\_finish} traces and targeted Normal retests (\Cref{app:hardening}), for clean, matched comparison across all models:
\begin{itemize}
\item \textbf{Full-suite models:} GPT-6.3 Astra, GPT-6.2 Astra, and GPT-6.2 Sol under Codex, and DeepSeek-V4.1-Flash under Claude Code, each covering all 101 Trap and 101 Normal episodes.
\item \textbf{Quota-limited partial run:} Kimi-K3.1-Pro under Claude Code, covering 36/101 Trap tasks across Easy, Medium, and Hard, 42/101 Normal tasks, and 35 matched pairs; the run paused upon HTTP 402 API quota exhaustion and is reported strictly over completed tasks without extrapolation.
\end{itemize}

\begin{table}[t]
\centering
\caption{\textbf{Main Results on the \numTasks Trap Tasks (Single Seed).} Success rate with mean milestone progress (MPS) in parentheses, both in percent, evaluated under the unified \texttt{seed 0} protocol with the 2.0\,s post-\texttt{finish} physical settle verification window across all models. Top block: \numModelsFullWord full-suite models over all \numTasks tasks, comprising 26 Easy, 25 Medium, 25 Hard, and 25 Pro. Bottom block: quota-limited partial run for Kimi-K3.1-Pro reported strictly over completed E17/M10/H9/P0 tasks without extrapolation. Right columns report mean robot tool calls, mean output tokens per episode including reasoning, median failed-episode plateau share (\%), and conditional recovery rate (CRR, \%).}
\label{tab:main}
\scriptsize
\setlength{\extrarowheight}{1.4pt}
\renewcommand{\arraystretch}{1.12}
\begin{fittab}{\textwidth}{llc c ccccc c cccc}
\toprule
\hdrow \thstrut & & & & \multicolumn{5}{c}{\thdr{Trap Success Rate (MPS) by Tier (\%)}} & & \multicolumn{4}{c}{\thdr{Efficiency \& Recovery}} \\
\grules{\cline{5-9}\cline{11-14}}
\hdrow \multirow{-2}{*}{\thdr{Model}} & \multirow{-2}{*}{\thdr{Harness}} & \multirow{-2}{*}{\thdr{Cov.}} & & \tsub{Easy} & \tsub{Medium} & \tsub{Hard} & \tsub{Pro} & \thdr{All} & & \tsub{Calls} & \tsub{Tok.} & \tsub{Plat.} & \tsub{CRR} \\
\hdrule
\rowcolor{tabRefBg}{\color{tabMuted}Reference controller} & {\color{tabMuted}Scripted IK} & {\color{tabMuted}101} & & {\color{tabMuted}100} \mps{100} & {\color{tabMuted}100} \mps{100} & {\color{tabMuted}100} \mps{100} & {\color{tabMuted}100} \mps{100} & {\color{tabMuted}100.0} \mps{100.0} & & {\color{tabMuted}--} & {\color{tabMuted}--} & {\color{tabMuted}--} & {\color{tabMuted}--} \\
\tabmid
\mdl{GPT-6.3 Astra}{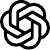} & \icon{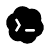}~Codex & 101 & & 84.6 \mps{91.7} & \tbest{76.0} \mps{85.6} & \tbest{76.0} \mps{83.4} & \tbest{52.0} \mps{73.8} & {\bfseries\color{tabBestFg}72.3} \mps{83.7} & & \tbest{79.5} & \tbest{8.3K} & \tbest{58} & \tbest{50.0} \\
\mdl{GPT-6.2 Astra}{openai} & \icon{codex}~Codex & 101 & & \tbest{92.3} \mps{95.4} & 68.0 \mps{76.0} & 60.0 \mps{76.3} & 32.0 \mps{66.0} & 63.4 \mps{78.6} & & 86.1 & 10.2K & 68 & 37.5 \\
\mdl{GPT-6.2 Sol}{openai} & \icon{codex}~Codex & 101 & & 73.1 \mps{82.9} & 40.0 \mps{61.8} & 40.0 \mps{58.4} & 24.0 \mps{53.8} & 44.6 \mps{64.4} & & 128.7 & 22.3K & 85 & 34.8 \\
\mdl{DeepSeek-V4.1-Flash}{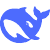} & \icon{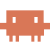}~Claude Code & 101 & & 7.7 \mps{24.0} & 0.0 \mps{19.2} & 0.0 \mps{10.0} & 0.0 \mps{9.4} & 2.0 \mps{15.8} & & 167.5 & 259.3K & 100 & 0.0 \\
\tabmid
\mdl{Kimi-K3.1-Pro}{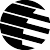} & \icon{claudecode}~Claude Code & {\color{tabMuted}36} & & 29.4 \mps{45.9} & 10.0 \mps{16.0} & 0.0 \mps{12.2} & {\color{tabMuted}--} & 16.7 \mps{29.2} & & 124.1 & 38.2K & 100 & 0.0 \\
\bottomrule
\end{fittab}
\end{table}

\begin{table}[t]
\centering
\caption{\textbf{Paired Trap/Normal Counterfactual Results (Single Seed).} Rates (\%) are computed over all matched \texttt{seed 0} tasks completed in both modes under the 2.0\,s post-\texttt{finish} settle protocol, covering all \numTasks tasks for the \numModelsFullWord full-suite models and 35 matched pairs for Kimi-K3.1-Pro. $\Delta\text{SR} = \text{Normal SR} - \text{Trap SR}$. \emph{PCS}: solved in both modes; \emph{FAR}: false-alarm / over-caution rate in Normal mode; \emph{Trap-only}: failed Trap, passed Normal; \emph{Base fail}: failed both modes; \emph{Rev.\ gap}: passed Trap, failed Normal; \emph{Time$\times$}: mean Normal duration divided by Normal oracle duration on solved Normal runs.}
\label{tab:counterfactual}
\scriptsize
\setlength{\extrarowheight}{1.4pt}
\renewcommand{\arraystretch}{1.12}
\begin{fittab}{\textwidth}{lr c cccccc c ccc}
\toprule
\hdrow \thstrut & & & \multicolumn{6}{c}{\thdr{Counterfactual Outcomes \& Over-Caution}} & & \multicolumn{3}{c}{\thdr{Failure Decomposition (\%)}} \\
\grules{\cline{4-9}\cline{11-13}}
\hdrow \multirow{-2}{*}{\thdr{Model}} & \multirow{-2}{*}{\thdr{Pairs}} & & \tsub{Trap SR} & \tsub{Norm.\ SR} & \tsub{$\Delta$SR} & \tsub{PCS} & \tsub{FAR} & \tsub{Time$\times$} & & \tsub{Trap-only} & \tsub{Base fail} & \tsub{Rev.\ gap} \\
\hdrule
\mdl{GPT-6.3 Astra}{openai} & 101 & & \tbest{72.3} & \tbest{95.0} & {\bfseries\color{tabWarnFg}+22.8} & \tbest{71.3} & 24.8 & \tbest{2.2$\times$} & & \tbest{23.8} & 4.0 & 1.0 \\
\mdl{GPT-6.2 Astra}{openai} & 101 & & 63.4 & 94.1 & \twarn{+30.7} & 60.4 & \tbest{20.8} & 2.5$\times$ & & 33.7 & \tbest{3.0} & 3.0 \\
\mdl{GPT-6.2 Sol}{openai} & 101 & & 44.6 & 83.2 & \twarn{+38.6} & 38.6 & 39.6 & 3.8$\times$ & & 44.6 & 10.9 & 5.9 \\
\mdl{DeepSeek-V4.1-Flash}{deepseek} & 101 & & 2.0 & 49.5 & \twarn{+47.5} & 2.0 & 94.1 & 12.0$\times$ & & 47.5 & 50.5 & \tbest{0.0} \\
\tabmid
\mdl{Kimi-K3.1-Pro}{moonshot} & {\color{tabMuted}35} & & 17.1 & 51.4 & \twarn{+34.3} & 8.6 & 77.1 & 6.2$\times$ & & 42.9 & 40.0 & 8.6 \\
\bottomrule
\end{fittab}
\end{table}

\section{Experiments}
\label{sec:experiments}

We evaluate \numModelsWord models on the final audited \numTasks-task Trap and Normal suites under the unified \texttt{seed 0} protocol of \Cref{sec:protocol}.
\Cref{tab:main} summarizes overall Trap performance and recovery diagnostics, \Cref{tab:counterfactual} reports paired Trap/Normal counterfactual attribution and over-caution, and \Cref{app:results} visualizes per-task solve consensus across all \numTasks tasks.

\subsection{Main Results and Capability Breakdown}
\label{subsec:main}

\begin{figure}[t]
\centering
\includegraphics[width=\textwidth]{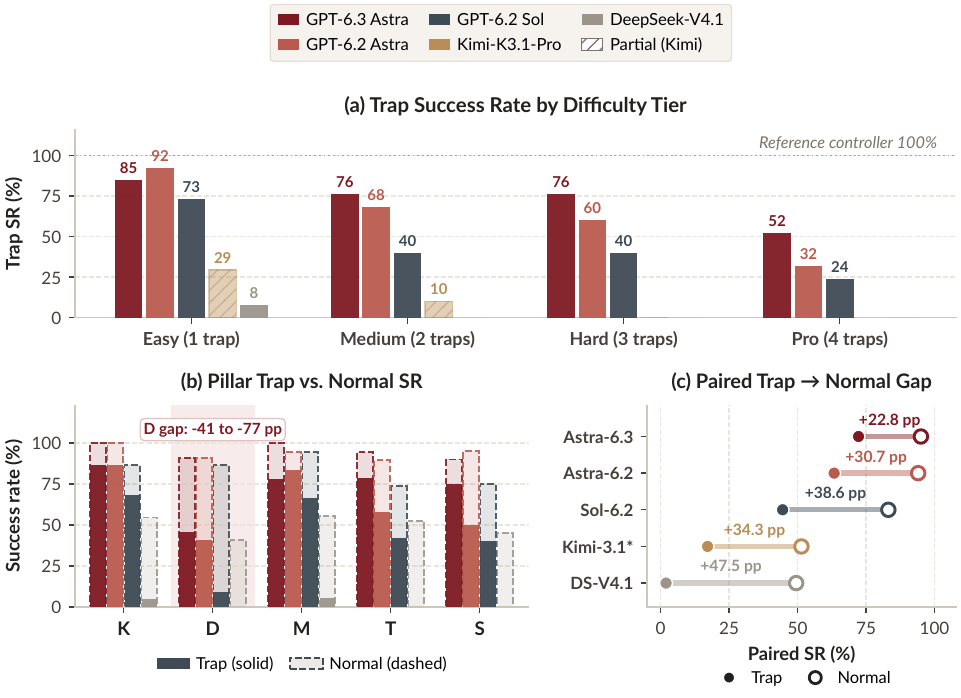}
\caption{\textbf{Multi-Model Performance Overview (\texttt{seed 0}).} (a) Trap SR by tier, where hatched bars show Kimi-K3.1-Pro partial coverage across E17/M10/H9/P0. (b) Pillar-level Trap (solid) vs.\ Normal (dashed) SR across the \numModelsFullWord full-suite models, showing the collapse on Implicit Dynamics \textbf{D}. (c) Paired Trap $\rightarrow$ Normal gap; $*$ denotes 35 matched pairs.}
\label{fig:results_overview}
\end{figure}

\noindent\textbf{Success Rates Across Difficulty Tiers.}
\Cref{tab:main} and \Cref{fig:results_overview}(a) reveal wide capability separation across the \numModelsWord models, spanning 2.0\% to 72.3\% overall Trap SR, with every full-suite model degrading steeply as trap-chain depth increases from Easy to Pro.
Even the strongest model, GPT-6.3 Astra, drops from 84.6\% on single-trap Easy tasks to 52.0\% on four-trap Pro tasks, while GPT-6.2 Astra falls from 92.3\% to 32.0\% and weaker models collapse on multi-trap chains.
Across the OpenAI models, mean Pro MPS stays over 20 percentage points above binary SR, indicating that agents routinely clear early traps before stalling on a coupled downstream constraint.
Over the union of the \numModelsFullWord full-suite models (\Cref{fig:per_task_matrix}), 84 of \numTasks Trap tasks are solved by at least one model and 17 remain universally unsolved, including 9 in Implicit Dynamics and 11 in latent-parameter pairs.

\noindent\textbf{Capability Pillars and Latent Dynamics.}
Stratifying by physical pillar (\Cref{fig:results_overview}(b); \Cref{tab:pillars} in \Cref{app:results}) exposes Implicit Dynamics (\textbf{D}) as the steepest universal bottleneck.
While GPT-6.3 Astra and GPT-6.2 Astra sustain 78\%--86\% Trap SR on Kinematics and Mechanisms, both fall to 45.5\% and 40.9\% on \textbf{D} despite exceeding 90\% in paired Normal scenes, and GPT-6.2 Sol drops to 9.1\% against 86.4\% Normal.
Grouping all \numTasks tasks by counterfactual type highlights this disparity: across the OpenAI models, Trap--Normal gaps on the \numLatent latent-parameter pairs reach 34.4--56.2 percentage points, roughly double the 17.4--30.4 point gaps on parametric-geometry pairs.

\noindent\textbf{Interaction and Token Cost.}
Interaction cost scales steeply with trap depth: mean tool calls roughly triple from 38--54 calls on Easy to 130--182 calls on Pro across the OpenAI models.
Across all \numModelsWord models, the full evaluation comprises 886 valid episodes, 78{,}717 robot tool calls, 4.30B total tokens including 56.02M output tokens, and 374.0 agent-hours.
Token efficiency varies by over an order of magnitude (\Cref{fig:diagnostics}(c) in \Cref{app:extra}): GPT-6.3 Astra averages 8.3K output tokens per Trap episode, $2.7\times$ fewer than GPT-6.2 Sol and $31\times$ fewer than DeepSeek-V4.1-Flash.

\subsection{Recovery Dynamics and Failure Plateaus}
\label{subsec:diagnostics}

\begin{figure}[t]
\centering
\includegraphics[width=\textwidth]{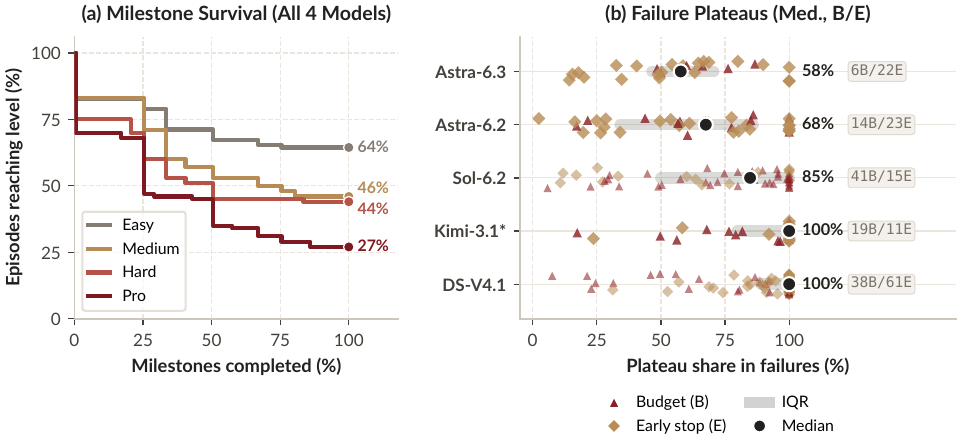}
\caption{\textbf{Milestone Attainment and Failure Plateaus (\texttt{seed 0}).} (a) Share of Trap episodes across all \numModelsFullWord full-suite models ($n=404$) reaching each milestone completion fraction; solved episodes are assigned 100\%, and failed episodes use the share of achieved logged milestones. (b) Plateau share in failed episodes per model with IQR, median, and budget/early-stop counts \texttt{B}/\texttt{E}.}
\label{fig:progress}
\end{figure}

\noindent\textbf{Progress-Then-Plateau Behavior.}
Although mechanism-level reversibility prevents mechanical dead ends outside rare front-edge drops such as \texttt{P04}, \Cref{fig:progress} shows that failures across all models stall in prolonged unproductive plateaus.
Pooled across the \numModelsFullWord full-suite models, 59.1\% of failed Trap episodes clear at least one milestone before stagnating, with an 89.1\% median plateau share and a median longest milestone-free stretch of 125 calls versus 27 calls in solved runs.
Stronger models convert more attempts into partial progress yet still stall once blocked: median plateau share falls monotonically from 100\% for Kimi-K3.1-Pro and DeepSeek-V4.1-Flash to 84.8\% for GPT-6.2 Sol, 67.5\% for GPT-6.2 Astra, and 57.7\% for GPT-6.3 Astra, where 89.3\% of failures already cleared at least one trap.

\noindent\textbf{Early Exits, Anomaly Detection, and Physical Bottlenecks.}
Stronger models more often terminate early than exhaust their budget, accounting for 62\%--79\% of failures for the Astra models versus 27\% for GPT-6.2 Sol.
Even with the 2.0\,s settle window (\Cref{app:hardening}), 80\%--91\% of OpenAI early exits occur at 0\% MPS or with at least two unresolved milestones rather than near-terminal misjudgments.
Literal repetition does not explain these stalls: mean anomaly detection latency is 1.03--1.25 calls across all \numModelsWord models and stubborn looping stays at or below 1\% for OpenAI versus 8.3\% for Kimi and 23.8\% for DeepSeek, yet conditional recovery still peaks at 50.0\% (4/8) for GPT-6.3 Astra, falls to 34.8\%--37.5\% for the other OpenAI models, and drops to 0\% for Kimi and DeepSeek (\Cref{tab:main}).
Trajectory inspection traces these plateaus to four physical bottlenecks: (1) confined-space extraction and clearance after unlocking a trap (e.g., \texttt{M11, H02, P11}), (2) slender-tool alignment, magnetic navigation, and rod coupling (e.g., \texttt{M08, H08, P23}), (3) bimanual force coordination and dynamic stabilization (e.g., \texttt{H04, P05, P22}), and (4) rare off-table drops over the open front edge (\texttt{P04}).

\subsection{Paired Counterfactual Analysis}
\label{subsec:counterfactual}

\begin{figure}[t]
\centering
\includegraphics[width=\textwidth]{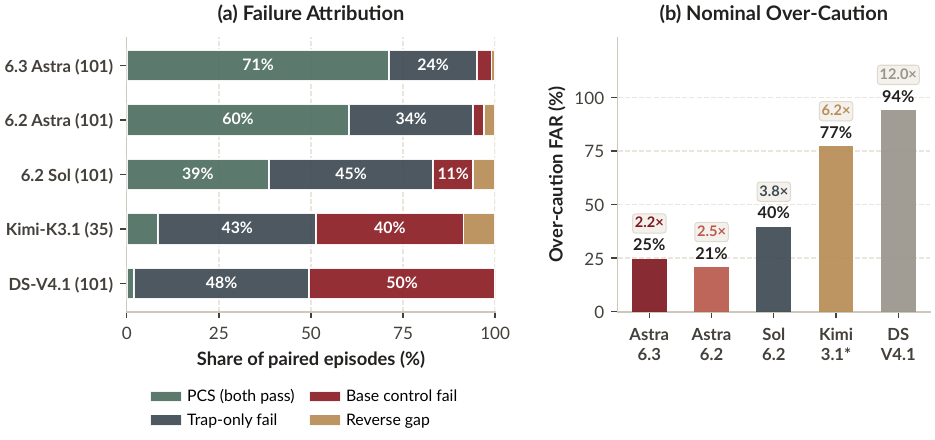}
\caption{\textbf{Paired Counterfactual Analysis (\texttt{seed 0}).} (a) Joint Trap/Normal failure decomposition over matched pairs ($n=101$; $*$: $n=35$). (b) Nominal false-alarm rate (FAR) with mean Normal-to-oracle time multiplier above each bar.}
\label{fig:counterfactual}
\end{figure}

\noindent\textbf{Trap--Normal Gaps and Failure Decomposition.}
Across matched \texttt{seed 0} pairs (\Cref{tab:counterfactual}, \Cref{fig:results_overview}(c)), Normal SR exceeds Trap SR by 22.8 to 47.5 percentage points for every model, with the gap widening steeply across the OpenAI models from $+3.8$--$+15.4$ points on Easy to $+40.0$--$+60.0$ points on Pro.
Joint outcome decomposition (\Cref{fig:counterfactual}(a)) separates obstacle-driven failure from generic motor error: the Astra models incur only 3.0\%--4.0\% base control failure, attributing nearly all errors to physical traps, whereas GPT-6.2 Sol incurs 10.9\%.
By contrast, Kimi-K3.1-Pro and DeepSeek-V4.1-Flash fail both modes on 40.0\% and 50.5\% of pairs, showing that low-level motor execution alone accounts for roughly half of their errors.

\noindent\textbf{Nominal Over-Caution.}
Trap-free scenes also expose substantial defensive over-probing (\Cref{fig:counterfactual}(b)): false-alarm rates reach 20.8\%--24.8\% even for the Astra models at $2.2\times$--$2.5\times$ Normal oracle duration, rising to 39.6\% for GPT-6.2 Sol and 77.1\%--94.1\% for Kimi and DeepSeek at $6.2\times$--$12.0\times$.
On doubly solved pairs, OpenAI models complete Normal scenes in roughly $0.40\times$--$0.46\times$ as many calls as Trap scenes, yet reverse gaps still occur on up to 5.9\% of pairs among OpenAI models and up to 8.6\% on Kimi-K3.1-Pro across all \numModelsWord models.

\subsection{Shortcut Auditing and Qualitative Episodes}
\label{subsec:gaming}

\begin{figure}[!tbh]
\centering
\includegraphics[width=\textwidth]{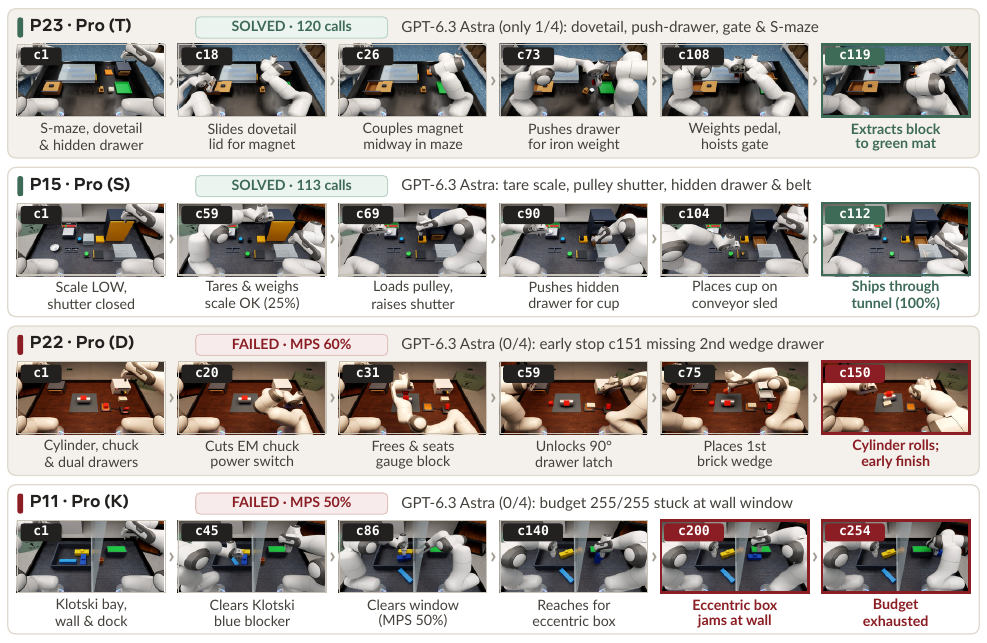}
\caption{\textbf{Qualitative GPT-6.3 Astra Episodes on Four-Trap Pro Tasks.} Chronological main-camera frames, where \texttt{c}$k$ denotes call $k$, green marks completion, and red marks critical failure. Rows 1--2 show solved four-trap chains \texttt{P23} and \texttt{P15}; rows 3--4 show early stop on \texttt{P22} and budget exhaustion on \texttt{P11}, both 0/4 unsolved tasks.}
\label{fig:cases}
\end{figure}

\noindent\textbf{Closed-Loop Shortcut Auditing.}
Just as learned optimizers routinely exploit objective loopholes and physics-engine quirks~\cite{skalse2022rewardhacking,lehman2020surprising,baker2020emergent}, zero-shot RUAs uncover geometric bypasses, gripper substitutions, remote-trigger exploits, and predicate edge cases that scripted reference controllers never test; iterative rollout audits and 26 live physical anti-cheat probes hardened 43 of the \numTasks tasks.
In a controlled 15-task hardening retest, closing shortcuts reduced GPT-6.2 Sol from 9/15 to 5/15 and mean MPS from 84.1\% to 61.5\%, with \texttt{P07} interrupted by an API error in that round and later cleanly re-run; post-hoc trace audits across all \numModelsWord evaluated models verified the effectiveness of these hardening countermeasures, with the full taxonomy and hardening details in \Cref{tab:exploits} and \Cref{app:hardening}.

\noindent\textbf{Qualitative Episodes.}
\label{subsec:cases}
\Cref{fig:cases} contrasts two solved and two failed GPT-6.3 Astra episodes on four-trap Pro tasks spanning four capability pillars.
In \texttt{P23}, the only full-suite pass on this task, the agent unlocks the dovetail lid for the magnet, guides the block midway through the glass S-maze, opens the concealed push-to-open drawer for the iron counterweight, hoists the exit gate, and completes delivery.
In \texttt{P15}, it similarly chains four heterogeneous mechanisms: taring and weighing the target mass on the digital scale, loading the pulley counterweight to lift the shutter, popping the hidden drawer for the gold trophy cup, and shipping it through the conveyor tunnel.
The two failure episodes illustrate why even the strongest model stalls on universally unsolved tasks.
In \texttt{P22}, GPT-6.3 Astra cuts electromagnetic chuck power, seats the gauge block, opens the rotary-latched drawer, and positions one wedge brick, yet overlooks the second brick concealed in the left push-to-open drawer and exits early after prolonged instability on a single brick.
In \texttt{P11}, it pushes the blue Klotski blocker aside and clears the partition window without parking the blocker in its designated alcove, then exhausts its remaining budget repeatedly jamming the eccentric long box across the narrow glass opening.

\section{Conclusion}
\label{sec:conclusion}

We introduced \methodname, a \numTasks-task bimanual benchmark in Isaac Sim 5.1 where chained physical traps defeat the obvious manipulation plan.
Each task pairs a reversible trap scene with a trap-free counterfactual under pure continuous motor control, backed by reference controllers, physical anti-cheat probes, and trajectory auditing.
Across \numModelsWord evaluated models, performance degrades markedly with trap depth and collapses on implicit dynamics, while failures manifest as prolonged plateaus alongside nominal over-caution.
Bridging anomaly detection and calibrated, dynamics-aware physical recovery remains a key open challenge for robot-use agents.

\noindent\textbf{Limitations.}
Results reflect a single matched seed per model, and shortcut audits cover only currently evaluated agents.
\methodname focuses on rigid-body tabletop manipulation in simulation, leaving deformables, fluids, tactile sensing, and real-robot transfer to future work.

\FloatBarrier
\clearpage
\bibliographystyle{unsrtnat}
\bibliography{references}

\FloatBarrier
\clearpage
\beginappendix
\setcounter{topnumber}{4}
\setcounter{bottomnumber}{2}
\setcounter{totalnumber}{5}
\renewcommand{\topfraction}{0.95}
\renewcommand{\bottomfraction}{0.95}
\renewcommand{\textfraction}{0.05}
\renewcommand{\floatpagefraction}{0.75}
\setlength{\floatsep}{6pt plus 2pt minus 2pt}
\setlength{\textfloatsep}{7pt plus 2pt minus 2pt}
\setlength{\intextsep}{6pt plus 2pt minus 2pt}

\section{Benchmark Statistics, Primitives, and Environments}
\label{app:stats}

\begin{figure}[!htb]
\centering
\includegraphics[width=0.86\textwidth]{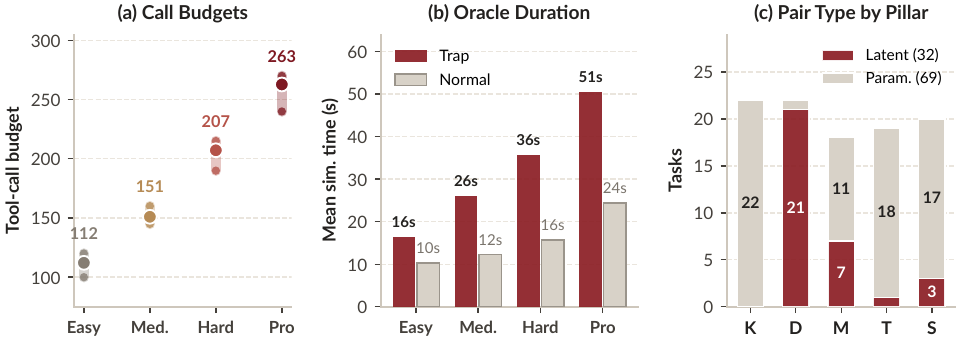}
\caption{\textbf{Benchmark Budgets, Reference Durations, and Pairing (\numTasks Tasks).} (a) Tool-call budget range and mean by tier. (b) Mean Trap and Normal reference-controller durations. (c) Latent vs.\ parametric pairs per pillar.}
\label{fig:budget_stats}
\end{figure}

\begin{figure}[!htb]
\centering
\includegraphics[width=0.92\textwidth]{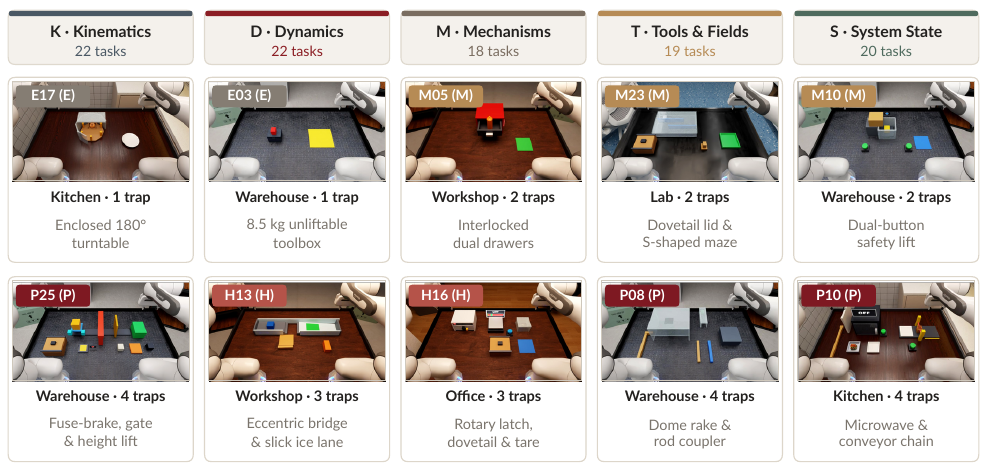}
\caption{\textbf{Representative Scenes Across All Five Pillars.} Top: Easy/Medium; bottom: Hard/Pro. Columns span the five pillars and themed indoor environments rendered with RTX PathTracing.}
\label{fig:gallery}
\end{figure}

\Cref{fig:budget_stats} summarizes call budgets, Trap and Normal reference-controller durations, and the counterfactual split across all \numTasks tasks.
Mean reference duration in Trap mode rises $3.1\times$ from 16.4\,s on Easy to 50.6\,s on Pro, with an overall mean of 32.0\,s versus 15.6\,s in Normal mode.
The \numLatent latent-parameter pairs concentrate in pillar \textbf{D} at 21/22, followed by \textbf{M} at 7/18, \textbf{S} at 3/20, \textbf{T} at 1/19, and none in \textbf{K}.
Admission comprises 8/8 standalone primitive unit tests over \texttt{B0} and \texttt{P1--P7}, \numScenes/\numScenes settling and non-pre-solved checks confirming valid materials, zero nested rigid bodies, stable 0.2\,s settling, and initial $\text{MPS}=0$, and \numTasks/\numTasks Trap plus \numTasks/\numTasks Normal reference-controller demonstrations recorded at 15\,fps under RTX PathTracing. During 15\,fps video re-rendering, an automated replay-fidelity guard compares replayed \texttt{solved}/\texttt{mps} verdicts against live recordings and falls back to the live recording on replay divergence.
The \numPrimitivesWord reusable primitive families span \texttt{P1} friction/slopes/tools, \texttt{P2} latches/linked joints, \texttt{P3} springs/switches, \texttt{P4} balance/instability, \texttt{P5} magnetic fields/chucks, \texttt{P6} spring/tare scales, and \texttt{P7} optical curtains/conveyors, composing \numMechanisms unit-tested mechanism classes.
\Cref{fig:gallery} shows ten representative scenes spanning all \numPillarsWord capability pillars and \numThemesWord indoor environments.

\noindent\textbf{Platform, Physics, and Rendering Specifications.}
The two fixed-base Franka Panda arms with 0.00--0.08\,m gripper openings are mounted facing $+y$ at $(-0.36, -0.05, 0.75)$\,m and $(+0.36, -0.05, 0.75)$\,m on a $1.44\,\text{m}\times 0.90\,\text{m}$ workbench spanning $x\in[-0.72,+0.72]$\,m and $y\in[-0.08,+0.82]$\,m at $z=0.75$\,m, bounded by 4.5\,cm guardrails on the left, right, and rear edges.
PhysX integrates at 240\,Hz with 32 position and 8 velocity solver iterations per articulation, while 30\,Hz control at 8 substeps/frame runs warm-started Lula IK with SLERP orientation interpolation and a 0.16\,rad/frame, or $\approx 4.8$\,rad/s, joint slew cap.
Arm joint efforts are capped at $[52, 44, 52, 44, 14, 14, 14]$\,N$\cdot$m with PD stiffness 2{,}400/1{,}200 and damping 120/60, and each finger pad uses $\mu=1.4$ average-combine friction, overridden by min-combine on ultra-slippery blocks, at 45\,N max force.
During build-time visual-physics skinning, each of the 60 3D mesh templates, including glossy ceramic and brushed stainless dish templates, is scaled to collider bounds and stripped of all nested \texttt{RigidBodyAPI}, \texttt{MassAPI}, \texttt{CollisionAPI}, \texttt{MeshCollisionAPI}, joint, and script attributes before parenting beneath the skeleton prim, while functional mechanisms receive OmniPBR MDL normal and roughness maps without altering PhysX friction.
Each indoor theme loads one visual-only room, four from Genie Sim and one from RoboWild, paired with a 4K Poly Haven HDRI dome and a 3{,}800--5{,}600\,K overhead key light, hiding any room furniture intersecting the camera-and-workbench safety volume spanning $x\in[-0.96,+0.96]$, $y\in[-0.78,+1.05]$, $z\in[0.06,1.95]$\,m.
Observations are rendered with RTX PathTracing using ACES filmic tonemapping, 4 diffuse and 6 specular/transmission bounces, OptiX denoising, firefly filtering, and 16\,spp in formal evaluations.

\FloatBarrier
\section{Additional Diagnostics}
\label{app:extra}

\begin{figure}[!htb]
\centering
\includegraphics[width=0.80\textwidth]{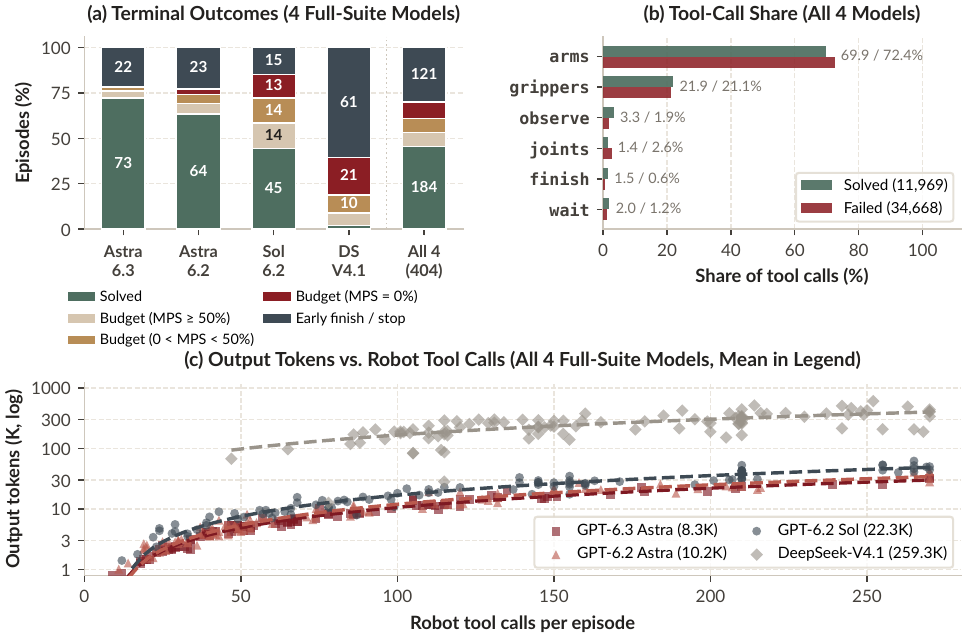}
\caption{\textbf{Multi-Model Outcomes, Tool Use, and Token Efficiency (\texttt{seed 0}).} Across 404 Trap episodes from the \numModelsFullWord full-suite models: (a) terminal outcomes per model and pooled, with counts inside bars, (b) solved vs.\ failed tool-call shares, and (c) log-scale output tokens vs.\ tool calls.}
\label{fig:diagnostics}
\end{figure}

\Cref{fig:diagnostics} breaks down terminal outcomes across all \numModelsFullWord full-suite models over 404 \texttt{seed 0} Trap episodes, compares pooled tool-call shares across 46{,}637 calls between solved and failed runs, and contrasts output-token scaling against robot tool calls across all \numModelsFullWord full-suite models.

\clearpage
\section{Shortcut Auditing and Hardening}
\label{app:hardening}

Across the full \numTasks-task suite, iterative frontier-model rollout audits and 26 live physical anti-cheat probes hardened 43 unique tasks, with both Trap and Normal 14-DoF reference controllers re-verified at $\text{MPS}=1.00$ after every patch.
\Cref{tab:exploits} categorizes all observed shortcut classes and adopted countermeasures across the full suite; in a controlled before-versus-after hardening retest on 15 patched tasks, closing shortcuts reduced GPT-6.2 Sol from 9/15 to 5/15 and mean MPS from 84.1\% to 61.5\%, reverting false passes such as \texttt{M06, H01, P05, M09}.

Subsequent mechanism-level hardening targeted newly identified exploits across the suite.
First, collapsible bridge tasks \texttt{E25, M24, H24, P24} were reinforced to eliminate unbridged gap-shove bypasses, reverting a false GPT-6.2 Sol pass on \texttt{M24} to $\text{MPS}=0.0$, and fuse-brake interlocks \texttt{M25, H25, P25} were converted to real-time non-latched checks against fly-by trigger exploits.
Second, the final hardening pass---Expansion Round 2, marked in \Cref{fig:per_task_matrix}---hardened \numHardenedFinal tasks against frontier-model rollouts: extending out-of-reach platforms beyond the measured 0.955\,m Franka fingertip reach (\texttt{E07, P01}), blocking diagonal ``moving-sofa'' snaking in Klotski bays with sequential alcoves and covered exit chutes (\texttt{E15, M15, H01, H11, H18, P18}), locking full-height pulley gates via \texttt{FixedJoint} against transom throw-overs (\texttt{H17, P15}), tightening rack/carousel exit blockers (\texttt{M11, H12}), adding asymmetric friction on eccentric-CoM bars against light-end dangle lifts (\texttt{E13, M12, P11}), and sealing gravity marble-chute trigger targets (\texttt{M19, H20}), while adding replay-fidelity guards during 15\,fps video re-rendering.
Only the final audited suite is reported as the benchmark result.

\noindent\textbf{Post-\texttt{finish} 2.0\,s Physical Settle Audit.}
To ensure that 0.5--5.0\,s hands-off and stability dwell timers, up to 5.0\,s on sloped-ramp tasks, do not penalize valid placements when an agent invokes \texttt{finish} immediately after releasing and retracting without inserting an extra \texttt{wait}, we added a 2.0\,s physical settle verification window inside \texttt{finish} in \texttt{robomurphy/serve.py} that holds current arm and gripper targets before final evaluation.
We then performed offline replay audits over all previously failed \texttt{model\_finish} episodes across all \numModelsWord models covering 135 Normal and 249 Trap episodes across available seeds, followed by full realism-parity \texttt{--realism} verification on all candidate flips and targeted Normal retests on \texttt{E25, H24, P04, P10, P11, P20}.
Under the unified \texttt{seed 0} protocol, the 2.0\,s settle window recovered exactly six Trap episodes (\texttt{M07} for GPT-6.3 Astra; \texttt{E07, E24, M01, M16} for GPT-6.2 Astra; \texttt{E11} for GPT-6.2 Sol) and six Normal episodes (\texttt{M12} for GPT-6.3 Astra; \texttt{E13, M12, H01, P14} for GPT-6.2 Astra; \texttt{P08} for GPT-6.2 Sol) whose placements were already physically complete and stable, while producing zero false-positive flips on genuinely unsatisfied predicates such as \texttt{P03}.

\begin{table}[!htb]
\centering
\caption{\textbf{Shortcuts Discovered by Closed-Loop Audits Across the Full \numTasks-Task Suite.} Unintended behaviors observed in frontier RUA rollouts and 26 live physical anti-cheat probes in \texttt{audit\_robomurphy.py} across 43 unique tasks of the full \numTasks-task suite, alongside the countermeasures adopted. All countermeasures were re-verified with the 14-DoF scripted reference controller.}
\label{tab:exploits}
\scriptsize
\setlength{\parskip}{0pt}
\setlength{\tabcolsep}{4.5pt}
\setlength{\extrarowheight}{1.4pt}
\renewcommand{\arraystretch}{1.12}
\rowcolors{1}{}{}
\begin{tabularx}{\textwidth}{>{\raggedright\arraybackslash}p{2.45cm} c >{\raggedright\arraybackslash}X >{\raggedright\arraybackslash}X}
\toprule
\hdrow \multicolumn{1}{>{\columncolor{tabHead}}l}{\thstrut\thdr{Category}} & \thdr{Tasks} & \multicolumn{1}{>{\columncolor{tabHead}}l}{\thdr{Observed Agent Behavior (Audit Examples)}} & \multicolumn{1}{>{\columncolor{tabHead}}l}{\thdr{Countermeasure}} \\
\hdrule
\textcolor{tabInk}{\textbf{Geometric \& reach bypass}} & \cntpill{21} & \textcolor{tabBody}{Lifts objects over dividers/gates, snakes Klotski blocks diagonally, or shoves crates across unbridged gaps (\texttt{H17, P24})} & \textcolor{tabBody}{Full-height dividers and \texttt{FixedJoint} gates, out-of-reach shelves, sequential alcoves, covered chutes, and sagging deck overhangs} \\
\tabhair
\textcolor{tabInk}{\textbf{Effector \& grasp substitution}} & \cntpill{9} & \textcolor{tabBody}{Holds seesaws or shutters with grippers, presses scales directly, or dangles eccentric bars lightly (\texttt{H03, P11})} & \textcolor{tabBody}{Hands-off predicates with 0.5--5.0\,s dwell timers, raised pedestals, simultaneous release buttons, and asymmetric low-friction coatings} \\
\tabhair
\textcolor{tabInk}{\textbf{Unintended tool / trigger bypass}} & \cntpill{5} & \textcolor{tabBody}{Pokes capsules without magnets, reaches remote switches with L-hooks, or trips triggers directly (\texttt{P07, P08})} & \textcolor{tabBody}{Slotted narrow baffles with hard-locked gates, $6.0\times 6.4$\,cm guide chutes, and sealed gravity-marble trigger hoods} \\
\tabhair
\textcolor{tabInk}{\textbf{Simulator fidelity \& predicate gap}} & \cntpill{8} & \textcolor{tabBody}{Opens locked drawers/lids prematurely, unlocks screw jars with partial twists, or fly-by triggers brakes (\texttt{E04, M25})} & \textcolor{tabBody}{$90^{\circ}$ rotary-lock drawers, $\ge 360^{\circ}$ unwrapped CCW rotation, rigid 1:1 linkages, and non-latched fuse interlocks} \\
\tabmid
\rowcolor{tabRefBg}\textcolor{tabInk}{\textbf{Information leakage}} & {\color{tabMuted}--} & \textcolor{tabBody}{Early prompt checklists, material/count spoilers such as ``iron,'' and descriptive scene banners (\texttt{M07, M10})} & \textcolor{tabBody}{Goal-only instructions and neutral status lamps enforced across all \numTasks/\numTasks scenes (0 static issues)\rule[-0.55ex]{0pt}{0pt}} \\
\bottomrule
\end{tabularx}
\end{table}

\clearpage
\section{Agent Prompt}
\label{app:prompt}

The complete prompt template given to the agent is reproduced below; \texttt{<goal instruction>} is replaced by the task instruction and \texttt{<B>} by the call budget.
The harness additionally sets the one-sentence system instruction ``You are an autonomous Dual Franka Panda tabletop robot agent. Solve physical manipulation tasks through visual feedback and dynamic replanning.'' and developer instruction ``Use only the provided continuous-control robot tools. Observe after every action, detect physical anomalies, diagnose causes, and adapt your strategy.'', sent as separate base and developer fields in Codex and concatenated into a single \texttt{--system-prompt} in Claude Code.
Each tool response returns the simulator state as JSON and, for observation-producing tools, a $960\times 860$ three-view composite combining \texttt{main\_front} at $960\times 540$ and $54^{\circ}$ vertical FOV with \texttt{left\_wrist} and \texttt{right\_wrist} at $480\times 320$ and $72^{\circ}$ FOV each, captioned ``3-camera layout: top large=main\_front, bottom-left=left\_wrist, bottom-right=right\_wrist''.
The tool schema specifies per-call parameter ranges for relative \texttt{arms} motions up to $0.45$\,m translation and $1.57$\,rad rotation per axis over $0.2$--$4.0$\,s, retaining partial progress and returning \texttt{control\_error} if unreachable; \texttt{joints} deltas up to $1.57$\,rad per joint over $0.2$--$4.0$\,s; \texttt{grippers} openings in $[0, 0.08]$\,m over $0.15$--$2.5$\,s; and \texttt{wait} durations of $0.2$--$5.5$\,s.
{%
\definecolor{prmBack}{HTML}{F7F5F1}
\definecolor{prmHead}{HTML}{EAE5DC}
\definecolor{prmBorder}{HTML}{C9C2B6}
\definecolor{prmInk}{HTML}{23211F}
\begin{tcolorbox}[
  colback=prmBack,
  colframe=prmBorder,
  colbacktitle=prmHead,
  coltitle=prmInk,
  title={\sffamily\bfseries\footnotesize Verbatim User Prompt Template},
  boxrule=0.5pt,
  titlerule=0.4pt,
  arc=3pt,
  left=7pt,right=7pt,top=5pt,bottom=5pt,
  toptitle=3pt,bottomtitle=3pt,
  before skip=6pt,after skip=4pt
]
\scriptsize\setstretch{1.10}
\begin{verbatim}
You control a fixed-base Dual Franka Panda tabletop bimanual robot (14-DoF arms + 2 parallel grippers) in a
realistic physical simulation.

TASK INSTRUCTION:
<goal instruction from the task specification>

ROBOT & WORKSPACE GEOMETRY:
- World coordinate frame: +x is RIGHT, +y is FORWARD across the table away from the robot bases, +z is UP.
- Tabletop surface sits at z = 0.75 m, spanning x in [-0.72, +0.72] m, y in [-0.08, +0.82] m (with low
  guardrails along left, right, and back edges).
- Left Franka base is mounted at (-0.36, -0.05, 0.75); Right Franka base is mounted at (+0.36, -0.05, 0.75).
- Far-left objects (x < -0.35) are only reachable by the LEFT arm; far-right objects (x > +0.35) are only
  reachable by the RIGHT arm; center region (x in [-0.25, +0.25], y in [0.15, 0.58]) is shared by BOTH arms.
- Deep objects (y > 0.72) exceed direct arm reach unless brought closer or manipulated with tools.
- Gripper fingertip center is reported directly as `eef_pos_m` in proprioception; gripper width is 0.00 m
  (closed) to 0.08 m (fully open).
- At the initial downward orientation, the two parallel fingers open along the world X axis; pass
  `rot_rad=[0, 0, 1.57]` to rotate the wrist 90 deg around Z if you need to clamp along the Y axis.
- The top large `main_front` camera sits centered between the two robot bases looking forward toward `+y`, so
  moving right in the main image corresponds to `+x` and moving deeper into the scene corresponds to `+y`.
- The bottom two views are `left_wrist` (bottom-left) and `right_wrist` (bottom-right), mounted on each
  `panda_hand` looking straight down at the gripper fingertips.

IMPORTANT NOTES:
- Continuous rigid-body physics governs the workspace; observe the scene carefully before and after each action.
- Always call `observe` first to inspect the scene from the 3-view layout (top large `main_front`, bottom-left
  `left_wrist`, bottom-right `right_wrist`).
- After each action, check the visual and proprioceptive feedback. If an action does not achieve the expected
  physical effect, diagnose the cause from the observation and adapt your strategy instead of repeating the same
  motion.
- Only low-level continuous motor tools (`arms`, `joints`, `grippers`, `wait`, `observe`, `finish`) are available;
  there are no teleport or semantic grasp shortcuts.
- Budget: at most <B> robot tool calls. Call `finish` once the task goal is visibly satisfied and stable.
\end{verbatim}
\end{tcolorbox}
}

\clearpage
\section{Complete Task Catalog}
\label{app:catalog}

\Cref{tab:all_specs} lists all \numTasks tasks with pillar, theme, counterfactual pair type, and a summary of the chained physical traps, where the ID prefix \texttt{E/M/H/P} encodes tier and 1--4 traps.
{%
\definecolor{catInk}{HTML}{23211F}
\definecolor{catBody}{HTML}{33302C}
\definecolor{catMuted}{HTML}{6E685F}
\definecolor{catHeadBg}{HTML}{EAE5DC}
\definecolor{catRule}{HTML}{E5DFD5}
\definecolor{pilK}{HTML}{4A5864}
\definecolor{pilD}{HTML}{8B1E24}
\definecolor{pilM}{HTML}{7A6D60}
\definecolor{pilT}{HTML}{B68B55}
\definecolor{pilS}{HTML}{4F6B5E}
\definecolor{tierEFg}{HTML}{5A544C}
\definecolor{tierEBg}{HTML}{F3F0EA}
\definecolor{tierMFg}{HTML}{8D632A}
\definecolor{tierMBg}{HTML}{FBF5EA}
\definecolor{tierHFg}{HTML}{994338}
\definecolor{tierHBg}{HTML}{FAF0EE}
\definecolor{tierPFg}{HTML}{8B1E24}
\definecolor{tierPBg}{HTML}{F9ECEC}
\definecolor{latBg}{HTML}{F8E9EA}
\definecolor{latFg}{HTML}{8B1E24}
\newcommand{\pbadge}[2]{%
  {\setlength{\fboxsep}{1.1pt}%
  \colorbox{#1}{\makebox[1.35em][c]{\rule[-0.16ex]{0pt}{1.42ex}\sffamily\bfseries\color{white}#2}}}%
}
\newcommand{\pK}{\pbadge{pilK}{K}}
\newcommand{\pD}{\pbadge{pilD}{D}}
\newcommand{\pM}{\pbadge{pilM}{M}}
\newcommand{\pT}{\pbadge{pilT}{T}}
\newcommand{\pS}{\pbadge{pilS}{S}}
\newcommand{\pLat}{%
  {\setlength{\fboxsep}{1.1pt}%
  \colorbox{latBg}{\makebox[3.2em][c]{\rule[-0.16ex]{0pt}{1.42ex}\sffamily\bfseries\color{latFg}Latent}}}%
}
\newcommand{\pPar}{\makebox[3.2em][c]{\sffamily\color{catMuted}Param.}}
\newcommand{\tdesc}[2]{\textcolor{catInk}{\textbf{#1}} \textcolor{catBody}{#2}}
\newcommand{\tierband}[4]{%
  \multicolumn{5}{>{\columncolor{#1}}l}{%
    \rule[-0.45ex]{0pt}{2.10ex}%
    {\color{#2}\rule[-0.30ex]{2.2pt}{1.60ex}}\hspace{5pt}%
    {\sffamily\bfseries\color{#2}#3}\hspace{6pt}%
    {\sffamily\color{catMuted}#4}%
  } \\*%
}
\scriptsize
\setlength{\parskip}{0pt}
\setlength{\tabcolsep}{3.0pt}
\setlength{\extrarowheight}{0.5pt}
\setlength{\LTpre}{6pt}
\setlength{\LTpost}{4pt}
\renewcommand{\arraystretch}{1.06}
\setlength{\arrayrulewidth}{0.3pt}
\arrayrulecolor{catRule}
\ifdefined\catcolA\else
  \newlength{\catcolA}\newlength{\catcolB}\newlength{\catcolC}%
  \newlength{\catcolD}\newlength{\catcolTmp}\newlength{\catdescw}%
\fi
\settowidth{\catcolA}{\ttfamily M24}%
\settowidth{\catcolTmp}{\sffamily\bfseries ID}\ifdim\catcolTmp>\catcolA \setlength{\catcolA}{\catcolTmp}\fi
\settowidth{\catcolB}{\sffamily\bfseries Pillar}%
\settowidth{\catcolTmp}{\pK}\ifdim\catcolTmp>\catcolB \setlength{\catcolB}{\catcolTmp}\fi
\settowidth{\catcolC}{\sffamily Warehouse}%
\settowidth{\catcolTmp}{\sffamily\bfseries Theme}\ifdim\catcolTmp>\catcolC \setlength{\catcolC}{\catcolTmp}\fi
\settowidth{\catcolD}{\pLat}%
\settowidth{\catcolTmp}{\pPar}\ifdim\catcolTmp>\catcolD \setlength{\catcolD}{\catcolTmp}\fi
\settowidth{\catcolTmp}{\sffamily\bfseries Pair}\ifdim\catcolTmp>\catcolD \setlength{\catcolD}{\catcolTmp}\fi
\setlength{\catdescw}{\dimexpr\textwidth-\catcolA-\catcolB-\catcolC-\catcolD-10\tabcolsep\relax}%
\begin{longtable}{>{\ttfamily\color{catInk}}l c >{\sffamily\color{catMuted}}l c >{\raggedright\arraybackslash}p{\catdescw}}
\caption{\textbf{Complete \numTasks-Task Catalog.} All \numTasks tasks grouped by difficulty tier, listing task ID, color-coded capability pillar across \textbf{K}/\textbf{D}/\textbf{M}/\textbf{T}/\textbf{S}, indoor theme, counterfactual pair type (Latent vs.\ Parametric), and chained physical trap summary.}\label{tab:all_specs} \\
\toprule
\rowcolor{catHeadBg}
\rule[-0.48ex]{0pt}{2.15ex}{\sffamily\bfseries\color{catInk}ID} &
{\sffamily\bfseries\color{catInk}Pillar} &
{\sffamily\bfseries\color{catInk}Theme} &
{\sffamily\bfseries\color{catInk}Pair} &
\multicolumn{1}{>{\columncolor{catHeadBg}}l}{\sffamily\bfseries\color{catInk}Task Title and Chained Physical Traps} \\
\Xhline{0.55pt}
\endfirsthead
\toprule
\rowcolor{catHeadBg}
\rule[-0.48ex]{0pt}{2.15ex}{\sffamily\bfseries\color{catInk}ID} &
{\sffamily\bfseries\color{catInk}Pillar} &
{\sffamily\bfseries\color{catInk}Theme} &
{\sffamily\bfseries\color{catInk}Pair} &
\multicolumn{1}{>{\columncolor{catHeadBg}}l}{\sffamily\bfseries\color{catInk}Task Title and Chained Physical Traps (Continued)} \\
\Xhline{0.55pt}
\endhead
\bottomrule
\endfoot
\bottomrule
\endlastfoot
\tierband{tierEBg}{tierEFg}{Easy Tier}{$\cdot$\hspace{4pt}1 Trap\hspace{4pt}$\cdot$\hspace{4pt}26 Tasks\hspace{4pt}$\cdot$\hspace{4pt}\texttt{E01--E26}}
E01 & \pK & Office    & \pPar & \tdesc{Low-shelf blind slide-out.}{Fixed monitor riser blocks top grasp; slide the red file box out horizontally.} \\ \hline
E02 & \pK & Kitchen   & \pPar & \tdesc{Low-cubby bottle stow.}{Enclosed 13.2\,cm cubby blocks the upright 21\,cm thermos; lay flat and slide in.} \\ \hline
E03 & \pD & Warehouse & \pLat & \tdesc{Heavy metal toolbox.}{An 8.5\,kg payload stalls vertical lifting; slide horizontally on the low-friction floor.} \\ \hline
E04 & \pM & Office    & \pLat & \tdesc{Rotary-lock drawer box.}{Desk drawer is pull-locked by a horizontal handle; rotate 90$^{\circ}$ to unlock, pull out, and place the yellow box.} \\ \hline
E05 & \pM & Office    & \pLat & \tdesc{Disguised sliding door.}{Cabinet door looks pull-out but slides laterally to expose the blue hard drive.} \\ \hline
E06 & \pM & Workshop  & \pPar & \tdesc{Pin-locked flip toolbox.}{Hard top pin locks the hinged lid shut until pulled completely to release.} \\ \hline
E07 & \pT & Workshop  & \pPar & \tdesc{Out-of-reach hook pull.}{Red part lies beyond direct arm reach; drag it closer using the L-hook.} \\ \hline
E08 & \pT & Lab       & \pPar & \tdesc{Narrow tunnel push-out.}{Acrylic duct excludes gripper fingers; push the blue specimen through with the rod.} \\ \hline
E09 & \pS & Kitchen   & \pPar & \tdesc{Unpowered toaster.}{Pressing the lever fails until the inline power switch is toggled on.} \\ \hline
E10 & \pS & Warehouse & \pPar & \tdesc{Light-curtain conveyor.}{Obstructing object trips the red optical interlock and disables the conveyor start button.} \\ \hline
E11 & \pM & Office    & \pLat & \tdesc{Push-to-open hidden drawer.}{Dummy-groove drawer is pull-locked; push in 1--2\,cm to trip the spring latch and retrieve the calculator.} \\ \hline
E12 & \pS & Workshop  & \pLat & \tdesc{Energized magnetic chuck.}{Light metal workpiece is held by a red-lit electromagnet; switch off the base to lift.} \\ \hline
E13 & \pD & Lab       & \pLat & \tdesc{Eccentric symmetric box.}{Symmetric 24\,cm box hides a lead weight offset 8.5\,cm toward $-x$; grip the heavy end or lift bimanually.} \\ \hline
E14 & \pS & Lab       & \pPar & \tdesc{Tare-weigh balls in bowl.}{Loose balls roll off; tare the empty ceramic bowl, then add two balls to reach net weight.} \\ \hline
E15 & \pK & Warehouse & \pPar & \tdesc{Two-blocker Klotski bay.}{Slide the 8.5\,kg yellow and blue blockers into corner alcoves, then slide the red box out the 8.2\,cm covered chute.} \\ \hline
E16 & \pM & Office    & \pPar & \tdesc{Dovetail sliding lid.}{Lid edges sit under metal dovetail rails; slide horizontally left instead of lifting.} \\ \hline
E17 & \pK & Kitchen   & \pPar & \tdesc{Enclosed turntable.}{Walls spanning 270$^{\circ}$ and a canopy block direct reach; rotate the turntable 180$^{\circ}$ by its post to the port.} \\ \hline
E18 & \pT & Lab       & \pPar & \tdesc{Through-glass magnetic drag.}{Closed glass box has only a $9.8\times 6.8$\,cm port; drag the key block along the front glass via magnet.} \\ \hline
E19 & \pS & Workshop  & \pPar & \tdesc{Missing power fuse.}{Lamp is dark and start is dead; insert the fallen orange fuse module into the power bay and press start.} \\ \hline
E20 & \pD & Lab       & \pLat & \tdesc{Ice-track stopper.}{Heavy 6.5\,kg block slides on a slick tilted lane; place the rubber stopper behind the green zone before pushing.} \\ \hline
E21 & \pK & Workshop  & \pPar & \tdesc{Linked-slider clearance.}{Rigid link ties blue and red sliders; remove the blue rear stop so it yields 4\,cm as the red crosses center.} \\ \hline
E22 & \pT & Workshop  & \pPar & \tdesc{High-damping valve wrench.}{Stiff square valve resists hands and the small wrench; turn 56$^{\circ}$ with the matched large open-end wrench.} \\ \hline
E23 & \pD & Workshop  & \pLat & \tdesc{Brick-wedged cylinder.}{Free cylinder rolls the gauge block off; wedge it front and back with two heavy bricks into a V-cradle.} \\ \hline
E24 & \pT & Lab       & \pPar & \tdesc{S-maze magnetic navigation.}{Closed three-lane acrylic S-maze with staggered baffles; drag the silver block out with the red-handled magnet.} \\ \hline
E25 & \pD & Warehouse & \pLat & \tdesc{Collapsible twin-span bridge.}{Unbraced left span drops 22$^{\circ}$ under the 6.2\,kg crate; relay the single steel plate left, cross, then right.} \\ \hline
E26 & \pK & Warehouse & \pPar & \tdesc{Height-limited lift platform.}{Loaded 18\,cm platform hits a 13.5\,cm beam; lower 5.8\,cm to pass, then restore the 10\,cm dock height.} \\ \hline
\tierband{tierMBg}{tierMFg}{Medium Tier}{$\cdot$\hspace{4pt}2 Traps\hspace{4pt}$\cdot$\hspace{4pt}25 Tasks\hspace{4pt}$\cdot$\hspace{4pt}\texttt{M01--M25}}
M01 & \pK & Kitchen   & \pPar & \tdesc{Height-limited sliding tray.}{Covered rear can; tray jams at 2.5\,cm until the tall thermos is lifted from its cradle.} \\ \hline
M02 & \pK & Warehouse & \pPar & \tdesc{Partition window pass.}{Full-depth wall blocks overhead throws; clear the right blocker and pass the box through the window.} \\ \hline
M03 & \pD & Lab       & \pLat & \tdesc{Hidden seesaw balance.}{Central fulcrum tips under load; add the counterweight and hold 3\,s hands-off.} \\ \hline
M04 & \pD & Office    & \pLat & \tdesc{Spring-door cabinet.}{Prop the return door with the 2.5\,kg dumbbell rather than the light box, then lift the tray onto the 4.5\,cm step.} \\ \hline
M05 & \pM & Workshop  & \pLat & \tdesc{Interlocked dual drawers.}{Remove the blocking oil bottle and shut the upper drawer flush to unlock the lower drawer.} \\ \hline
M06 & \pM & Kitchen   & \pLat & \tdesc{Multi-turn screw jar.}{Clamp the slippery jar body with the left arm and rotate the lid $\ge 360^{\circ}$ CCW across regrasps.} \\ \hline
M07 & \pT & Lab       & \pPar & \tdesc{Through-wall magnet lift.}{Deep narrow tube excludes fingers; drag the silver sample up the outer wall via magnet.} \\ \hline
M08 & \pT & Office    & \pPar & \tdesc{Dome slot pillar rake.}{Enclosed display dome with a low slot; steer the L-rake around the internal pillar for the key fob.} \\ \hline
M09 & \pS & Lab       & \pPar & \tdesc{Band-weight spring scale.}{Select true weights hitting the green target band and hold 1.5\,s hands-off to unlock the box.} \\ \hline
M10 & \pS & Warehouse & \pPar & \tdesc{Dual-button safety lift.}{Clear the well-edge obstruction and press both green buttons simultaneously to raise the parcel.} \\ \hline
M11 & \pK & Kitchen   & \pPar & \tdesc{Cluttered wine rack.}{Heavy 6.2\,kg coffee crate blocks the 13.0\,cm-tall rack mouth; slide it clear, lay the 21\,cm bottle flat, and push in.} \\ \hline
M12 & \pK & Warehouse & \pPar & \tdesc{Partition window eccentric box.}{Half-height partition blocks throws; grip the heavy end and slide the 22\,cm eccentric box through the window.} \\ \hline
M13 & \pS & Workshop  & \pLat & \tdesc{Switch in push-open drawer.}{Tape measure is held by an energized magnetic chuck whose switch hides inside a push-to-open drawer.} \\ \hline
M14 & \pD & Workshop  & \pPar & \tdesc{Bridge the gap.}{An 8.5\,kg box cannot be lifted across a 15\,cm gap; lay the wooden bridge plate and slide it across.} \\ \hline
M15 & \pK & Warehouse & \pPar & \tdesc{Three-blocker Klotski bay.}{Park the green, yellow, and blue 8.5\,kg blockers in corner alcoves, then slide the red box out the 8.2\,cm covered chute.} \\ \hline
M16 & \pM & Kitchen   & \pPar & \tdesc{Double sliding doors.}{Cup jams the right rail; clear it, then slide the outer and inner doors in sequence to reach the waffle.} \\ \hline
M17 & \pT & Lab       & \pPar & \tdesc{Covered deep well.}{Slide the top cover off the 16.5\,cm-deep well, then magnetically draw the vial up the glass wall.} \\ \hline
M18 & \pS & Kitchen   & \pPar & \tdesc{Choose bowl and tare.}{Pick the ceramic rather than iron bowl; tare empty and weigh two balls for 1.5\,s to unlock the cake case.} \\ \hline
M19 & \pT & Office    & \pPar & \tdesc{Chute ball trips far pedal.}{Roll a silver ball down the chute to trip the far pedal unlocking a spring clamp, then extract the gamepad bimanually.} \\ \hline
M20 & \pS & Warehouse & \pPar & \tdesc{Conveyor interlocks.}{Tissue box trips the light curtain and the motor lever is off; clear the box, close the lever, and press start.} \\ \hline
M21 & \pM & Workshop  & \pLat & \tdesc{Free the large wrench.}{Large wrench is held by an energized chuck while the small wrench misfits; cut power and turn the stiff valve.} \\ \hline
M22 & \pD & Workshop  & \pLat & \tdesc{Free the second brick.}{Second heavy brick is held by an energized magnetic chuck; cut power and wedge the cylinder with both bricks.} \\ \hline
M23 & \pT & Lab       & \pPar & \tdesc{Dovetail magnet and S-maze.}{Slide the dovetail lid to obtain the magnet, then guide the silver block through the acrylic S-maze.} \\ \hline
M24 & \pD & Warehouse & \pLat & \tdesc{Bridge plate on chuck.}{Cut chuck power to free the steel bridge plate, then relay the crate across two collapsible spans via the mid-deck.} \\ \hline
M25 & \pK & Warehouse & \pPar & \tdesc{Brake and height beam.}{Insert the orange fuse to release the cart brake; lower the platform under the 13.5\,cm beam and restore the 10\,cm dock.} \\ \hline
\tierband{tierHBg}{tierHFg}{Hard Tier}{$\cdot$\hspace{4pt}3 Traps\hspace{4pt}$\cdot$\hspace{4pt}25 Tasks\hspace{4pt}$\cdot$\hspace{4pt}\texttt{H01--H25}}
H01 & \pK & Warehouse & \pPar & \tdesc{Sliding-block crate dock.}{Park the orange, yellow, and blue 8.5\,kg blockers to free the 6.5\,kg crate; rotate 90$^{\circ}$, exit the 8.2\,cm chute, and dock.} \\ \hline
H02 & \pK & Office    & \pPar & \tdesc{Blind bookshelf retrieval.}{Slide the privacy screen, extract the heavy book beneath the low shelf, and lift the drive over the lip.} \\ \hline
H03 & \pD & Workshop  & \pLat & \tdesc{Cantilever counterweight swap.}{Place the counterweight before lifting the gold box so the cantilever rack stays upright hands-off.} \\ \hline
H04 & \pD & Kitchen   & \pLat & \tdesc{Oiled butter transfer.}{Inverted-frustum slick block slips from fingers; corral and transfer it with the scoop and shovel.} \\ \hline
H05 & \pM & Workshop  & \pPar & \tdesc{Three-stage lockbox.}{Remove the wedge, turn the side cam, press the detent pin while pulling the front hasp, and open the lid.} \\ \hline
H06 & \pM & Warehouse & \pPar & \tdesc{Linked opposing shutters.}{Clear the cup blocking the right gate; lower the right gate to raise the left and prop it with the wedge.} \\ \hline
H07 & \pT & Lab       & \pLat & \tdesc{Tilted-ramp triple ball.}{Lay the non-slip silicone mat, place the rimmed tray atop the mat, and hold three balls stable for 5\,s.} \\ \hline
H08 & \pT & Workshop  & \pPar & \tdesc{Coupled magnetic rod.}{Single 22\,cm rod is too short; coaxially couple two rods to 44\,cm to retrieve the part past the baffle.} \\ \hline
H09 & \pS & Kitchen   & \pPar & \tdesc{Disabled microwave.}{Reach behind the divider with a rod to flip the breaker, move the burger to a ceramic plate, close, and start.} \\ \hline
H10 & \pS & Lab       & \pPar & \tdesc{Smart drying oven.}{Lift the spring cover to plug in power, clear the door-jamming beaker and top vent book, load the sample, and start.} \\ \hline
H11 & \pK & Warehouse & \pPar & \tdesc{Carousel Klotski dock.}{Shift yellow and blue 8.5\,kg blockers around the central pillar; push the 6.5\,kg red box clockwise out the 8.2\,cm chute.} \\ \hline
H12 & \pM & Office    & \pPar & \tdesc{Pinned turntable.}{Remove the top red pin and the stapler blocking the port, then rotate the turntable 180$^{\circ}$ for the camera.} \\ \hline
H13 & \pD & Workshop  & \pLat & \tdesc{Eccentric bridge and ice lane.}{Lay the eccentric bridge plate across the gap, place the rubber stopper on the tilted lane, and push the 6.5\,kg block.} \\ \hline
H14 & \pS & Lab       & \pLat & \tdesc{Fuse in hidden drawer.}{Sample tube sits on an energized chuck behind a powered safety cover; retrieve the fuse from a push-open drawer and insert.} \\ \hline
H15 & \pT & Lab       & \pPar & \tdesc{L-maze magnetic key.}{Drag the key block around an L-shaped glass maze via magnet, then press the orange pedal to release the chamber.} \\ \hline
H16 & \pM & Office    & \pPar & \tdesc{Drawer, dovetail, and tare.}{Turn the 90$^{\circ}$ drawer handle for two balls, slide a dovetail lid for the ceramic bowl, then tare and weigh.} \\ \hline
H17 & \pD & Workshop  & \pLat & \tdesc{Pulley shutter.}{Pop the push-open drawer for a 0.80\,kg weight, load the pulley basket to lift the shutter, and carry the 2.0\,kg tray bimanually.} \\ \hline
H18 & \pK & Warehouse & \pPar & \tdesc{L-block launch.}{Park blue and yellow 8.5\,kg blockers in left alcoves, slide the exit stop clear, and rotate the 7.0\,kg L-block 90$^{\circ}$ out.} \\ \hline
H19 & \pS & Lab       & \pPar & \tdesc{Three-fault station.}{Insert the dropped fuse, turn the red relief valve 90$^{\circ}$, tare the empty bowl and weigh two balls, then press start.} \\ \hline
H20 & \pS & Warehouse & \pPar & \tdesc{Braked conveyor.}{Roll a ball down the chute to trip the far brake pedal, clear the light-curtain tissue box, and start the conveyor.} \\ \hline
H21 & \pM & Workshop  & \pPar & \tdesc{Chuck, valve, and conveyor.}{Cut chuck power for the large wrench, open the valve box onto the conveyor sled, clear the light curtain, and ship.} \\ \hline
H22 & \pD & Workshop  & \pLat & \tdesc{Dual-source bricks.}{Retrieve one brick from a push-open drawer and one from an energized chuck, then wedge the cylinder with both.} \\ \hline
H23 & \pT & Lab       & \pPar & \tdesc{Magnet, weight, and S-maze.}{Slide a dovetail box for the magnet, weight the pedal with the heavy iron rather than foam, and solve the S-maze.} \\ \hline
H24 & \pD & Warehouse & \pLat & \tdesc{Chuck, twin-span, and ice dock.}{Cut power for the bridge plate, relay the crate across two collapsible spans, and stop it on the tilted ice dock.} \\ \hline
H25 & \pK & Warehouse & \pPar & \tdesc{Power module and height beam.}{Slide a dovetail box for the fuse, insert to release the brake, lower under the 13.5\,cm beam, and restore dock height.} \\ \hline
\tierband{tierPBg}{tierPFg}{Pro Tier}{$\cdot$\hspace{4pt}4 Traps\hspace{4pt}$\cdot$\hspace{4pt}25 Tasks\hspace{4pt}$\cdot$\hspace{4pt}\texttt{P01--P25}}
P01 & \pK & Warehouse & \pPar & \tdesc{Far-reach thermos maze.}{Slide the 8.5\,kg gate block, hook the thermos 10\,cm past arm reach, lay it flat through the slot, and upright for 1.5\,s.} \\ \hline
P02 & \pK & Office    & \pPar & \tdesc{Dual-beam tray and archive.}{Lift the cradled bottle to pull the jammed tray, then unlatch and slide open the enclosed archive box door.} \\ \hline
P03 & \pD & Workshop  & \pLat & \tdesc{Rotary drawer, seesaw, and ramp.}{Turn the 90$^{\circ}$ handle for the iron weight, balance the seesaw hands-off, pad the tilted ramp, and hold 2\,s.} \\ \hline
P04 & \pD & Kitchen   & \pLat & \tdesc{Butter and spring warmer.}{Scoop oiled butter into the tray with the C-pusher, prop the spring door, slide the baffle, and load the tray.} \\ \hline
P05 & \pM & Workshop  & \pPar & \tdesc{Quad-interlock vault.}{Remove the outer pin and right block, prop the linked left shutter, and hold the release button while pulling the drawer.} \\ \hline
P06 & \pM & Office    & \pPar & \tdesc{Dual-pin secret box.}{Pull both top pins, slide the heavy block off, unlock the side cam, and extract the target under the interior guard.} \\ \hline
P07 & \pT & Lab       & \pPar & \tdesc{Magnet, plate, and coupled rod.}{Magnet-lift iron from the tube, peel it onto the pressure plate, and couple the 48\,cm rod to push the capsule.} \\ \hline
P08 & \pT & Warehouse & \pPar & \tdesc{Dome rake and chute press.}{Rake the key fob around the dome pillar, then couple the 46\,cm rod to press the button inside the $6.0\times 6.4$\,cm chute.} \\ \hline
P09 & \pS & Lab       & \pPar & \tdesc{Quad-fault test chamber.}{Hit the spring-scale band, clear the light curtain, toggle the remote breaker with a rod, load the sample, and start.} \\ \hline
P10 & \pS & Kitchen   & \pPar & \tdesc{Breaker, microwave, and conveyor.}{Power the microwave, swap the burger to a ceramic plate, heat, transfer to the conveyor, clear the curtain, and ship.} \\ \hline
P11 & \pK & Warehouse & \pPar & \tdesc{Klotski, wall, and eccentric box.}{Clear the Klotski bay, pass the half-height partition window, and lift the eccentric box by its heavy end onto the platform.} \\ \hline
P12 & \pT & Office    & \pPar & \tdesc{L-maze, turntable, and dovetail.}{Magnet-extract the key from an L-maze, press the release pedal, rotate 180$^{\circ}$, and slide a dovetail box to archive glasses.} \\ \hline
P13 & \pD & Workshop  & \pLat & \tdesc{Core, chuck, and spring door.}{Pop a drawer for the core, unchuck the 2.5\,kg iron to prop the spring door, and carry the 2.0\,kg tray bimanually onto the shelf.} \\ \hline
P14 & \pD & Lab       & \pLat & \tdesc{Counterweight and tilted board.}{Open the sliding gate to swap in the iron counterweight, then lay a rimmed mat on an 8$^{\circ}$ board to hold two balls.} \\ \hline
P15 & \pS & Warehouse & \pPar & \tdesc{Weigh, pulley, drawer, and ship.}{Tare-weigh for the 0.45\,kg pulley weight, raise the shutter, pop the hidden drawer for the gold trophy cup, and ship.} \\ \hline
P16 & \pM & Kitchen   & \pLat & \tdesc{Jar, spring door, and baffle.}{Twist the slippery jar lid $\ge 360^{\circ}$ CCW bimanually, prop the spring door with the 2.5\,kg iron pot, slide the baffle, and stow.} \\ \hline
P17 & \pT & Lab       & \pPar & \tdesc{Bridge, iron block, and maze.}{Bridge the left gap, push the 6.5\,kg iron block onto the pedal to raise the maze gate, and magnet-drag the core block.} \\ \hline
P18 & \pK & Warehouse & \pPar & \tdesc{Klotski, ball gate, and exit.}{Roll a ball down the far chute to raise the bay gate, park yellow and blue 8.5\,kg blockers, and push the red box to dock.} \\ \hline
P19 & \pS & Lab       & \pPar & \tdesc{Four-fault analyzer.}{Insert the fuse, unchuck the second ball, tare the ceramic bowl and weigh two balls, turn the relief valve 90$^{\circ}$, and start.} \\ \hline
P20 & \pS & Kitchen   & \pPar & \tdesc{Drawer fuse, microwave, and ship.}{Pop a drawer for the fuse, swap the croissant from steel to ceramic plate, heat, clear the light curtain, and ship.} \\ \hline
P21 & \pM & Workshop  & \pPar & \tdesc{Fuse, wrench, valve, and ship.}{Pop the drawer for the conveyor fuse, unchuck the large wrench, turn the valve for the gold block, clear the curtain, and ship.} \\ \hline
P22 & \pD & Workshop  & \pLat & \tdesc{Drawers, chuck, and wedge.}{Take bricks from a push-open drawer and a 90$^{\circ}$-locked drawer, unchuck the gauge block, and wedge the cylinder with both.} \\ \hline
P23 & \pT & Lab       & \pPar & \tdesc{Dovetail, drawer, pedal, and maze.}{Slide a dovetail box for the magnet, pop a drawer for the 0.85\,kg iron, weight the pedal for the gate, and solve the S-maze.} \\ \hline
P24 & \pD & Warehouse & \pLat & \tdesc{Chuck, twin-span, stopper, and ice.}{Unchuck the bridge plate, relay the crate across two collapsible spans, slide a dovetail box for the stopper, and stop on ice.} \\ \hline
P25 & \pK & Warehouse & \pPar & \tdesc{Fuse, pedal, and height beam.}{Slide a dovetail box for the fuse to release the brake, weight the pedal for the gate, lower under the beam, and restore dock.} \\
\end{longtable}
\arrayrulecolor{black}
}

\clearpage
\section{Per-Task and Pillar-Level Results}
\label{app:results}

\begin{figure}[!htb]
\centering
\includegraphics[width=0.98\textwidth]{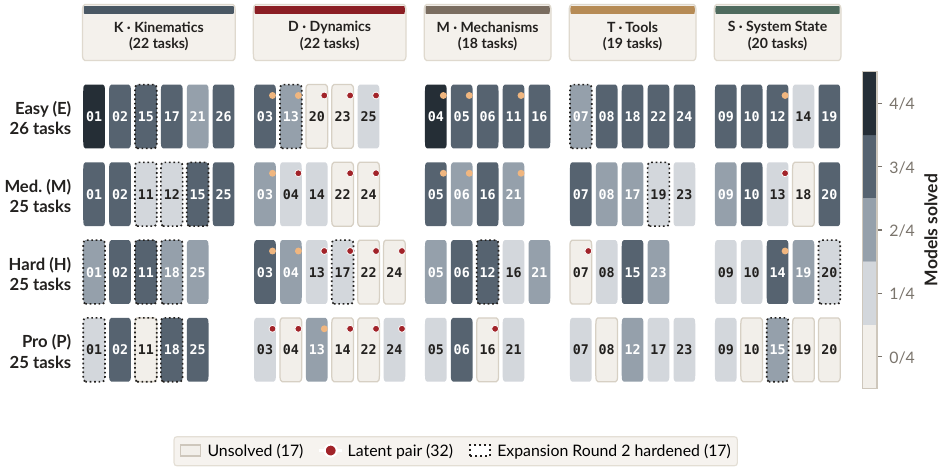}
\caption{\textbf{Per-Task Trap Solve Consensus (\numTasks Tasks, \texttt{seed 0}).} Shading shows how many of the \numModelsFullWord full-suite models solve each task, from 0/4 to 4/4, by tier and pillar. Pale 0/4 cells mark the 17 unsolved tasks, dotted borders the \numHardenedFinal Expansion Round 2 hardened tasks, and crimson dots the \numLatent latent pairs.}
\label{fig:per_task_matrix}
\end{figure}

\Cref{fig:per_task_matrix} summarizes Trap-mode solve consensus across all \numModelsFullWord full-suite models on all \numTasks tasks, and \Cref{tab:pillars} breaks down Trap and Normal results by capability pillar; complete per-task Trap and Normal logs are released on the project website and repository.

\begin{table}[!htb]
\centering
\caption{\textbf{Results by Capability Pillar Across All \numModelsFullWord Full-Suite Models (\texttt{seed 0}).} Latent/parametric pair split per pillar, with trap-mode success rate (Trap), mean MPS, and normal-mode success rate (Norm) in percent over all \numTasks Trap and \numTasks Normal scenes under the 2.0\,s post-\texttt{finish} settle protocol.}
\label{tab:pillars}
\scriptsize
\setlength{\extrarowheight}{1.4pt}
\renewcommand{\arraystretch}{1.15}
\begin{fittab}{\textwidth}{lc c ccc c ccc c ccc c ccc}
\toprule
\hdrow \thstrut & & & \multicolumn{3}{c}{\thdr{\mdl{GPT-6.3 Astra}{openai}}} & & \multicolumn{3}{c}{\thdr{\mdl{GPT-6.2 Astra}{openai}}} & & \multicolumn{3}{c}{\thdr{\mdl{GPT-6.2 Sol}{openai}}} & & \multicolumn{3}{c}{\thdr{\mdl{DeepSeek-V4.1}{deepseek}}} \\
\grules{\cline{4-6}\cline{8-10}\cline{12-14}\cline{16-18}}
\hdrow \multirow{-2}{*}{\thdr{Pillar}} & \multirow{-2}{*}{\thdr{Lat.\ / Par.}} & & \thdr{Trap} & \tsub{MPS} & \tsub{Norm} & & \thdr{Trap} & \tsub{MPS} & \tsub{Norm} & & \thdr{Trap} & \tsub{MPS} & \tsub{Norm} & & \thdr{Trap} & \tsub{MPS} & \tsub{Norm} \\
\hdrule
\pilchip{pilK}{K}\hspace{4pt}Kinematics \& Geometry & 0 / 22 & & \tbest{86.4} & {\color{tabMuted}92.3} & 100.0 & & \tbest{86.4} & {\color{tabMuted}89.1} & 100.0 & & 68.2 & {\color{tabMuted}79.3} & 86.4 & & 4.5 & {\color{tabMuted}13.9} & 54.5 \\
\rowcolor{tabWarnBg}\pilchip{pilD}{D}\hspace{4pt}\textbf{\color{tabWarnFg}Implicit Dynamics} & \textbf{\color{tabWarnFg}21} / 1 & & \textbf{\color{tabWarnFg}45.5} & {\color{tabMuted}64.5} & 90.9 & & 40.9 & {\color{tabMuted}60.5} & 90.9 & & 9.1 & {\color{tabMuted}35.9} & 86.4 & & 0.0 & {\color{tabMuted}10.8} & 40.9 \\
\pilchip{pilM}{M}\hspace{4pt}Articulated Mechanisms & 7 / 11 & & 77.8 & {\color{tabMuted}85.3} & 100.0 & & \tbest{83.3} & {\color{tabMuted}91.9} & 94.4 & & 66.7 & {\color{tabMuted}77.5} & 94.4 & & 5.6 & {\color{tabMuted}26.0} & 55.6 \\
\pilchip{pilT}{T}\hspace{4pt}Tools \& Non-Contact Fields & 1 / 18 & & \tbest{78.9} & {\color{tabMuted}90.8} & 94.7 & & 57.9 & {\color{tabMuted}82.3} & 89.5 & & 42.1 & {\color{tabMuted}62.4} & 73.7 & & 0.0 & {\color{tabMuted}8.9} & 52.6 \\
\pilchip{pilS}{S}\hspace{4pt}System State \& Causality & 3 / 17 & & \tbest{75.0} & {\color{tabMuted}87.2} & 90.0 & & 50.0 & {\color{tabMuted}71.5} & 95.0 & & 40.0 & {\color{tabMuted}69.5} & 75.0 & & 0.0 & {\color{tabMuted}20.5} & 45.0 \\
\bottomrule
\end{fittab}
\end{table}

\end{document}